\documentclass[10pt,twocolumn,letterpaper]{article}

\usepackage{cvpr}

\usepackage[T1]{fontenc}
\usepackage{algorithm}
\usepackage{algpseudocode}

\DeclareMathOperator*{\argmax}{arg\,max}

\definecolor{linkblue}{rgb}{0.21,0.49,0.74}
\usepackage[pagebackref,breaklinks,colorlinks,allcolors=linkblue]{hyperref}

\title{ReCollage: Self-Supervised Token Collages as Memory for \\Controllable Video Generation}

\author{
Wenqi Ouyang$^{1}$ \quad
Yifan Zhou$^{1}$ \quad
Yuxi Wang$^{1}$ \quad
Yushi Lan$^{1}$ \quad
Zeqi Xiao$^{1}$ \\
Xiaoyang Kang$^{2}$ \quad
Lei Yang$^{3}$ \quad
Shuai Yang$^{4}$ \quad
Xingang Pan$^{1}$ \\[0.6em]
$^{1}$S-Lab, Nanyang Technological University \quad
$^{2}$Independent Researcher \quad
$^{3}$SenseTime Research \\
$^{4}$Wangxuan Institute of Computer Technology, Peking University \\[0.6em]
{\tt\small \url{https://vicky0522.github.io/recollage-webpage/}}
}

\begin{document}

\addtocontents{toc}{\protect\setcounter{tocdepth}{-1}}

\twocolumn[{%
\renewcommand\twocolumn[1][]{#1}%
\maketitle
\begin{center}
    \centering
    \vspace{-1em}
    \includegraphics[width=\textwidth]{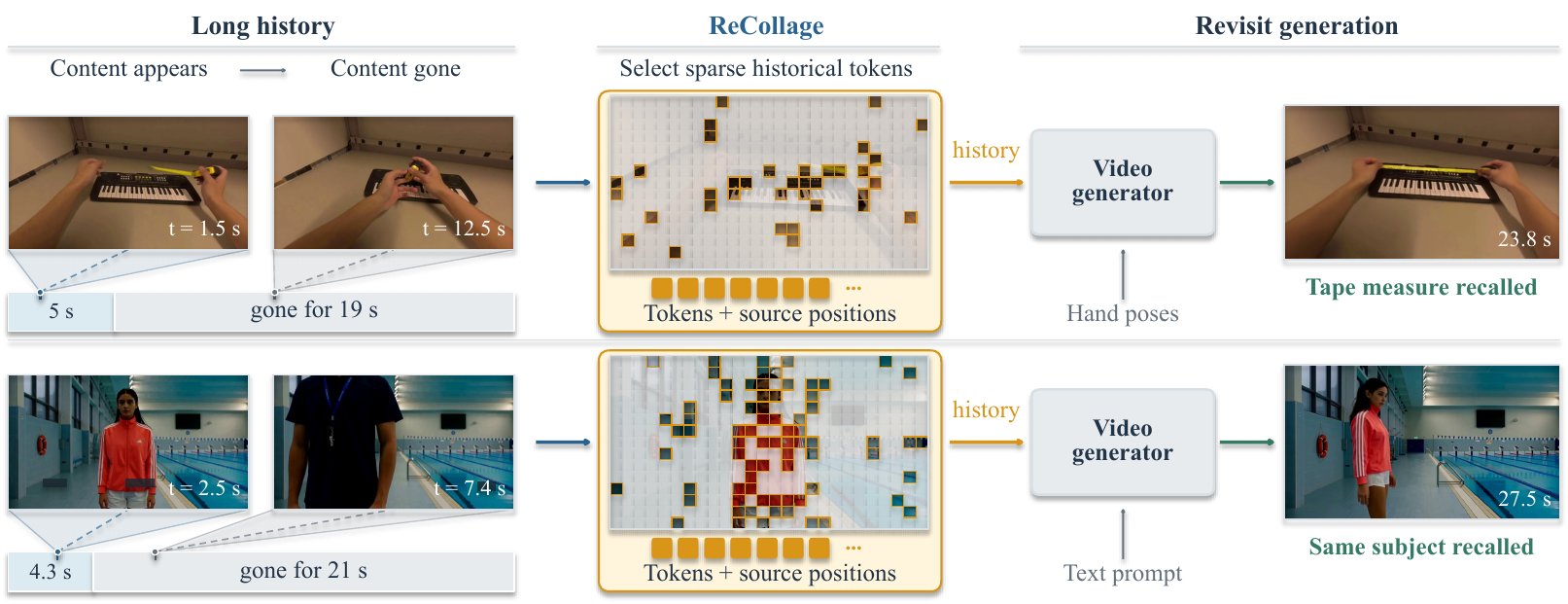}
    \captionof{figure}{\textbf{ReCollage compresses history into collage memory for video generation.} Left: content appears and later leaves the view. Middle: ReCollage selects sparse video tokens with source positions. Right: conditioning on this memory recovers previously observed content during a revisit.}
    \label{fig:teaser}
\end{center}%
}]

\begin{figure*}[t]
\centering
\begin{subfigure}[b]{0.57\textwidth}
\centering
\includegraphics[height=104pt]{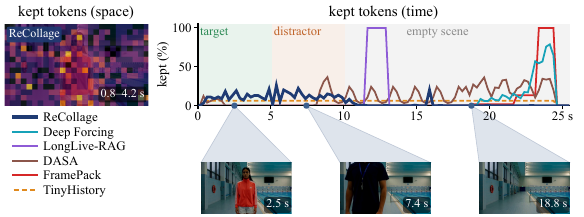}
\caption{What the selector keeps.}
\label{fig:probe_keep}
\end{subfigure}\hfill
\begin{subfigure}[b]{0.42\textwidth}
\centering
\includegraphics[height=104pt]{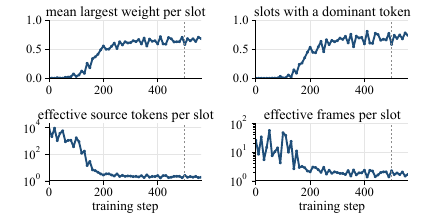}
\caption{How the selection emerges.}
\label{fig:probe_train}
\end{subfigure}
\caption{\textbf{What ReCollage keeps, and how it learns to keep it.} (a) For the bottom clip of \cref{fig:teaser}, the spatial and temporal density of kept tokens for each method. (b) Selection statistics of the encoder during reconstruction training: mean largest weight per slot; fraction of slots with largest weight $>0.5$; median effective source tokens and frames per slot (log scale).}
\label{fig:probe}
\vspace{-1em}
\end{figure*}

\begin{abstract}
Long video generation requires history compression that preserves informative content to maintain consistency within limited context budgets.
Existing KV-cache policies remain compatible with high-performing autoregressive models by selecting informative history tokens, but often rely on hand-designed rules that overlook uneven information density or favor recent observations. 
Reconstruction-based compression learns adaptive memory representations, but requires additional generator training to use them, complicating integration with existing high-performing video diffusion models.
To combine the strengths of both approaches, we introduce ReCollage, a self-supervised method that learns through reconstruction to select informative VAE tokens from past frames as collage memory for video generation. A context encoder compresses history via learnable queries into the collage memory, which is supplied as an inpainting condition to a video diffusion model for reconstruction. During training, content-dependent selections that retain informative VAE tokens while reducing redundancy emerge, making collage an effective history representation. The frozen selector supports two interfaces: sparse memory conditioning and an autoregressive KV-cache policy. We evaluate them on general and revisit benchmarks spanning jointly hand-and-camera-controlled generation and text-to-video generation. Under matched memory budgets, ReCollage improves the recovery of content despite intervening distractors and repetitive intervals. These experiments demonstrate ReCollage's effectiveness for long-video history compression.
\end{abstract}

\section{Introduction}
\label{intro}
Video generation is increasingly used to simulate environments that respond to text, camera motion, and human actions~\cite{wang2026hand2world,worldplay,lingbotworldv2}. However, maintaining consistency over long interactions remains challenging due to limited context budgets. Reconstruction-based compression methods use self-supervised reconstruction training to learn compact video representations that adaptively preserve information over long contexts. However, integrating these representations into existing high-performing video diffusion models often requires costly additional training~\cite{chandratreya2026millivid,ouyang2025tokensgen,jiang2025lovic}.
Another line of work combines distillation~\cite{yin2025causvid,huang2025selfforcing,zhu2026causalforcing,zhao2026causalforcingpp,liu2026rollingforcing,yang2026longlive} with KV-cache compression to support longer autoregressive generation. By using informative tokens directly from the cache, these methods avoid retraining the generator to consume new memory representations. However, they often rely on hand-crafted token selection rules~\cite{deepforcing,longliverag,xu2026sparseforcing}, such as favoring recent observations, which can discard informative early content and impair long-term recall. In contrast, reconstruction-based methods adaptively preserve informative content, mitigating this limitation.

This motivates a question: \emph{can we combine the benefits of self-supervised reconstruction with token selection in the generator's native representation space?} To this end, we propose ReCollage, which uses self-supervised reconstruction to learn to compress video history by selecting a subset of its VAE tokens. The reconstruction objective encourages the compressor to retain informative content within a limited token budget, while token selection preserves the original representation space. This enables integration with distillation-based approaches and existing powerful video models~\cite{wan2025,wanfuncontrol,lingbotworld,lingbotworldv2}, either directly or with lightweight fine-tuning.

However, this raises two key challenges: making token selection and the associated source-position information differentiable, and compressing long videos into a controlled number of tokens under limited context budgets, a constraint also faced by KV-cache methods~\cite{deepforcing,xu2026sparseforcing}. AdaMAE~\cite{bandara2023adamae} learns discrete token sampling through policy gradients for masked video autoencoding, but focuses on short, low-resolution videos with few selected tokens. KATok~\cite{lee2026katok} trains a VAE to learn per-token keep-or-drop decisions, using sparsity regularization to reduce the expected number of retained tokens without explicitly enforcing a per-video token budget.
ReCollage addresses these challenges through three core designs: (1) A context encoder uses a fixed set of learnable queries to select informative VAE tokens from history, forming the collage memory. (2) A coupled collage-and-scatter mechanism makes selection differentiable. Each query first produces assignment weights over the history, forming a collage token as a weighted sum of the original VAE patches. We then reuse these weights to scatter the collage back onto the source video grid, yielding a soft-masked history that preserves the original spatiotemporal layout. The assignments differentiably determine both the content and magnitude at each position. (3) The VDM takes the soft-masked history as an inpainting condition to reconstruct the input video, allowing reconstruction gradients to train token selection differentiably under a fixed budget. After training, the frozen encoder selects history VAE tokens as memory for downstream generation, either directly or with lightweight fine-tuning.

Our analysis shows that sharp, content-dependent selection emerges during training. At initialization, each query slot distributes its weight broadly across source tokens. As training progresses, the assignments sharpen and concentrate on a few spatiotemporally localized patches (\cref{fig:probe_train}). The resulting selections also adapt to video content. For the bottom example in \cref{fig:teaser}, we visualize spatial token retention frequencies as heatmaps, where brighter regions indicate more frequent retention. The heatmaps emphasize the person's appearance, while the temporal distributions show sparse token retention during prolonged periods of repetitive, static observations when the subjects are absent (\cref{fig:probe_keep}). Together, these observations suggest that the encoder allocates its memory budget based on content, preserving informative evidence while reducing redundancy. In contrast, fixed sampling and recency-based schedules (\eg, TinyHistory~\cite{zhang2026tinyhistory}, FramePack~\cite{zhang2025framepack}) do not adapt to the content.

Compressed memory is used for video generation in two ways: either by lightweight fine-tuning to consume it (\eg, TinyHistory~\cite{zhang2026tinyhistory} and FramePack~\cite{zhang2025framepack}) or by compressing an autoregressive generator's KV cache without additional training~\cite{deepforcing,longliverag,ji2026forcingkv}.
A key strength of ReCollage is that it \emph{supports both interfaces}. For \emph{sparse memory conditioning}, we use LoRA to fine-tune a predictor conditioned on the selected tokens. For \emph{training-free autoregressive KV-cache policy}, new and retained historical tokens compete for a fixed set of query slots, determining which corresponding KV entries are kept for subsequent generation. ReCollage thus serves both as a sparse conditioning interface for adapted predictors and as a plug-in KV cache policy for existing autoregressive generators.

We first evaluate ReCollage's KV-cache policy on text-to-video benchmarks following Deep Forcing~\cite{deepforcing} and LongLive-RAG~\cite{longliverag}, but find these benchmarks offer limited insight into long-term memory retention. We therefore introduce revisit benchmarks with unevenly distributed information: relevant content appears in the history, leaves view, and must later be recovered. To evaluate sparse memory conditioning, we design revisit benchmarks on jointly hand-and-camera-controlled tasks, focusing on object reappearance. We stress-test all methods with distractors or prolonged repetitive intervals between the initial appearance and the revisit, testing whether they retain relevant content. Under matched memory budgets, ReCollage improves consistency across all settings. Competing methods often lose object details, change a subject's appearance, or fail to recover the target, whereas ReCollage preserves more evidence that supports faithful revisits. \Cref{fig:teaser} illustrates recovery after roughly 20 seconds of target absence, despite the intervening distractors or repeated static observations. 

Our contributions are threefold:
\begin{itemize}
    \item We introduce self-supervised reconstruction training for content-adaptive video history compression in the generator's VAE domain, using a differentiable collage-and-scatter interface to learn token selection with source-position information.
    \item We demonstrate support for both memory interfaces of the learned selector: sparse memory conditioning and autoregressive KV-cache policy.
    \item We evaluate ReCollage on both general and revisit benchmarks spanning jointly hand-and-camera-controlled and text-to-video generation, demonstrating improved consistency of historical content under matched memory budgets.
\end{itemize}

\begin{figure*}[!t]
    \centering
    \includegraphics[width=\linewidth]{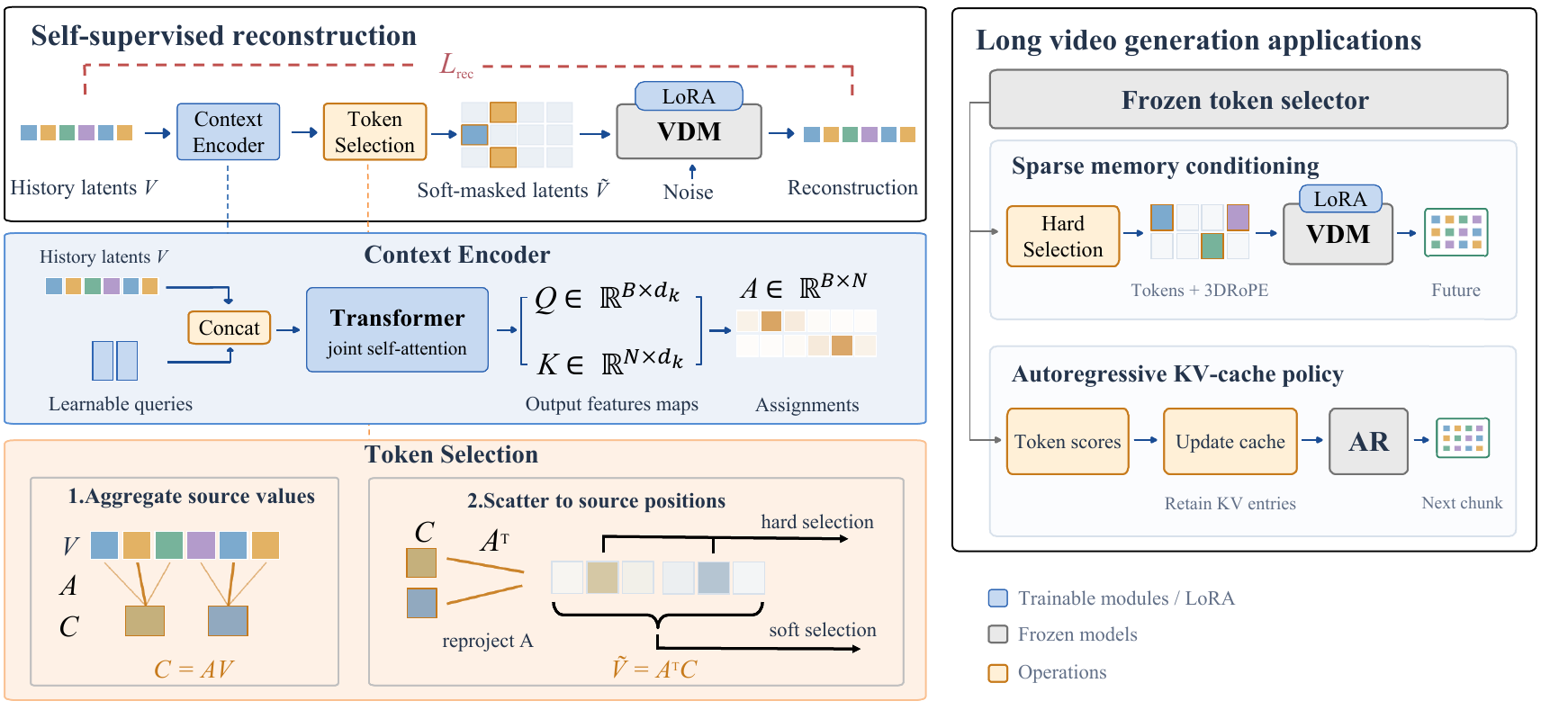}
    \vspace{-2em}
    \caption{\textbf{ReCollage overview.}
    \textbf{Left:} Query--key assignments $A$ read unprojected VAE patches $V$ into a token collage $C=AV$, which is scattered back as $A^\top C$ to condition video diffusion model (VDM) reconstruction.
    \textbf{Right:} The frozen selector provides (1) sparse tokens with source spatiotemporal 3D-RoPE, requiring predictor fine-tuning; (2) autoregressive memory updated by per-query competition over new and retained token logits. }
    \label{fig:architecture}
    \vspace{-1em}
\end{figure*}

\section{Related work}
\label{related_work}

\subsection{Video compression}
\label{sec:related_compression}

Learned video compression spans rate-distortion optimization~\cite{lu2019dvc}, holistic query-based tokenization~\cite{wang2025larp}, and content-adaptive token budgets~\cite{yan2025elastictok,lee2026katok}. Efficient visual representation learning reduces tokens through learned aggregation~\cite{ryoo2021tokenlearner}, similarity-based merging~\cite{bolya2023tome}, or motion-guided pruning~\cite{hwang2024everest}. VideoMAE~\cite{tong2022videomae} and AdaMAE~\cite{bandara2023adamae} learn through masked reconstruction, with AdaMAE adapting visible-token sampling via policy gradients. Long-VMNet~\cite{gurukar2025longvmnet} learns patch selection for fixed-size memory in video understanding. ReCollage learns differentiable, content-adaptive selection through reconstruction, retaining native VAE tokens within a fixed conditioning budget for future generation.

\subsection{Memory management for long video generation}
\label{sec:related_memory}

\paragraph{Retrieval-based memory.}
Historical frames are retrieved using camera geometry and FoV overlap~\cite{worldmem,worldplay,yu2025contextmemory} or learned content descriptors~\cite{longliverag}, limiting active context without necessarily bounding history storage. Learned access mechanisms use shallow-layer query tokens~\cite{yu2026memlearner} or chunk-level attention routing~\cite{cai2025moc}. ReCollage provides complementary, content-adaptive compression that can be combined with these retrieval mechanisms.

\paragraph{Rule-based retention and compression.}
Fixed temporal sampling and rolling windows~\cite{huang2025selfforcing} bound context but can discard distant evidence. Compression policies use temporal proximity or feature similarity~\cite{zhang2025framepack}, viewpoint relevance~\cite{worldpack}, attention participation~\cite{deepforcing}, head-specific static and similarity-based pruning~\cite{ji2026forcingkv}, or exponential moving averages~\cite{memrope}. WorldTrace~\cite{wu2026worldtrace} assigns virtual positions to compressed summaries or retained scene traces. Geometry-based methods use depth and camera poses to compose retrieved latent patches in the queried view~\cite{yu2026mosaicmem} or maintain a persistent 3D latent cache~\cite{wang2026latentspatialmemory}.

\paragraph{Hierarchical generation.}
Global planning reduces context demands through keyframes with recursive diffusion-based interpolation~\cite{yin2023nuwaxl} or video-wide semantic tokens guiding clip synthesis~\cite{ouyang2025tokensgen,semanticgen}, maintaining consistency without a growing, fully detailed causal history.

\paragraph{Learned memory representations and selection.}
Learned compression uses pretrained history embeddings jointly adapted with the generator~\cite{zhang2026tinyhistory}, video--text representations~\cite{jiang2025lovic}, or recursive fixed-budget latent memory~\cite{wu2026infiniteworld}. Recurrent alternatives employ gated attention queries~\cite{echo-infinity}, hybrid local attention and state-space memory~\cite{videossm}, or test-time-trained neural hidden states~\cite{dalal2025tttvideo}. SlotMemory~\cite{dou2026slotmemory} instead preserves original KV tokens, indexed by object-centric slots for prompt- and context-dependent retrieval. ReCollage preserves native values through self-supervised selection of input-space VAE patches.

\section{ReCollage: Self-supervised token collages as memory}
\label{sec:app}
\subsection{Problem setup and overview}
\label{sec:app_overview}

We study how to represent a video history $H$ as compact memory for generating a video segment $Y$ conditioned on $c$, such as text, camera motion, or hand poses. We learn to select a sparse collection of historical video tokens, termed a \emph{collage memory}. Specifically, a pretrained video VAE encodes $H$ into latents, which are patchified into $N$ tokens $V=[v_1,\ldots,v_N]^\top\in\mathbb{R}^{N\times d_v}$. Each token has a source position $p_j=(t_j,h_j,w_j)$ on the latent patch grid. Given a budget of $B\ll N$ memory slots, our goal is to retain informative collage memory $\mathcal{M}(H) = \{(v_j,p_j):j=\{1,..., B\}\}$ for future generation, where $\mathcal{M}(H)$ is a list of value-position pairs of video tokens.

ReCollage learns this collage memory through self-supervised reconstruction. A context encoder uses learnable queries to form the collage memory, which is then supplied as an inpainting condition to a video diffusion model to reconstruct the input video. For future video prediction, we freeze the context encoder and use the selected collage memory as history, as shown in the right of \cref{fig:architecture}.

\subsection{Self-supervised token collages}
\label{sec:recollage_selection}
\begin{table*}[t]
\centering
\footnotesize
\setlength{\tabcolsep}{5pt}
\caption{\textbf{Auto-regressive text-conditioned generation with LongLive}~\cite{yang2026longlive} on the general benchmark (128 MovieGenBench prompts, 30\,s, 60\,s, and 120\,s). Bold/underline mark best/second-best values within each length. Avg. Rank is averaged over the six VBench-Long metrics and computed from unrounded metric values. $^\dagger$Training-free version. Results with Causal Forcing are in \cref{tab:stream_cf}.}
\label{tab:stream_general}
\begin{tabular}{l ccccccc}
\toprule
Method & Subject$\uparrow$ & Background$\uparrow$ & Motion$\uparrow$ & Dynamic$\uparrow$ & Aesthetic$\uparrow$ & Imaging$\uparrow$ & Avg. Rank$\downarrow$ \\
\midrule
\multicolumn{8}{l}{\emph{30\,s generation}} \\
Deep Forcing~\cite{deepforcing} & 97.73 & 96.73 & 98.76 & 39.43 & 58.33 & 66.82 & 5.17 \\
ToMe~\cite{bolya2023tome}         & 97.75 & \underline{96.84} & \underline{98.92} & 40.42 & \underline{58.71} & 66.96 & \underline{2.83} \\
MemRoPE~\cite{memrope}      & \underline{97.75} & 96.81 & 98.87 & 38.33 & 58.23 & 67.58 & 4.00 \\
LongLive-RAG~\cite{longliverag} & 97.71 & 96.81 & 98.81 & \textbf{44.32} & 58.44 & \textbf{67.73} & 3.33 \\
DASA$^\dagger$~\cite{he2026dynamics} & 97.72 & 96.83 & \textbf{98.94} & 38.07 & \textbf{59.01} & 67.31 & 3.33 \\
ReCollage    & \textbf{97.82} & \textbf{96.85} & 98.86 & \underline{42.45} & 58.43 & \underline{67.69} & \textbf{2.33} \\
\midrule
\multicolumn{8}{l}{\emph{60\,s generation}} \\
Deep Forcing & 97.46 & 96.51 & 98.69 & 39.35 & 57.84 & 66.54 & 4.83 \\
ToMe         & 97.54 & 96.68 & \underline{98.90} & 39.30 & \underline{57.91} & 66.12 & 3.67 \\
MemRoPE      & 97.53 & 96.67 & 98.85 & 39.69 & 57.50 & 67.40 & 4.17 \\
LongLive-RAG & 97.53 & 96.69 & 98.76 & \textbf{45.94} & 57.73 & \underline{67.63} & \underline{3.33} \\
DASA$^\dagger$ & \textbf{97.60} & \textbf{96.71} & \textbf{98.98} & 34.56 & \textbf{58.66} & 66.16 & \textbf{2.50} \\
ReCollage    & \underline{97.57} & \underline{96.71} & 98.80 & \underline{45.70} & 57.81 & \textbf{67.86} & \textbf{2.50} \\
\midrule
\multicolumn{8}{l}{\emph{120\,s generation}} \\
Deep Forcing & 97.36 & 96.42 & 98.60 & 40.16 & 57.43 & 64.67 & 5.17 \\
ToMe         & 97.39 & 96.56 & \underline{98.91} & 39.43 & 57.68 & 64.95 & 3.50 \\
MemRoPE      & 97.32 & 96.53 & 98.79 & 41.72 & 56.78 & 66.04 & 4.17 \\
LongLive-RAG & 97.36 & 96.53 & 98.72 & \underline{46.15} & 57.31 & \textbf{66.56} & 3.67 \\
DASA$^\dagger$ & \textbf{97.58} & \textbf{96.68} & \textbf{99.03} & 29.26 & \textbf{58.13} & 65.09 & \underline{2.33} \\
ReCollage    & \underline{97.49} & \underline{96.65} & 98.76 & \textbf{46.56} & \underline{57.75} & \underline{66.14} & \textbf{2.17} \\
\bottomrule
\end{tabular}
\end{table*}

\paragraph{Content-dependent assignments with native token values.}
The $N$ history patches and $B$ learnable query tokens are concatenated together and sent to the {\bf context encoder}. The context encoder consists of a stack of Transformer blocks followed by a final selection head. The former employs self-attention to jointly process the tokens, resulting in history features $f_{h}$ and query features $f_{q}$. The selection head then produces query projections $Q=W_{q}f_{q}, Q\in\mathbb{R}^{B\times d_k}$ and history projections $K=W_{k}f_{h}, K\in\mathbb{R}^{N\times d_k}$. The selection head then computes the scaled dot-product scores with softmax:
\begin{equation}
    A=\operatorname{softmax}_{N}\!\left(\frac{QK^\top}{\tau\sqrt{d_k}}\right),
    \qquad C=AV,
    \label{eq:recollage_selection}
\end{equation}
where $\tau>0$ is a temperature, and the softmax is taken over valid history positions. Each row of $A\in\mathbb{R}^{B\times N}$ specifies how one memory slot draws information from the history, and $C\in\mathbb{R}^{B\times d_v}$ is the {\bf token collage}. We use the source VAE patches as values $V$, without a learned value or output projection in the selection head. Each collage slot is a convex combination of source VAE patches, making the learned collage transferable to the prediction model's token-embedding interface.

\paragraph{Learning without discrete sampling through the selection interface.}
The token collage $C$ produced by \cref{eq:recollage_selection} lacks source patch position information. However, directly choosing token indices is non-differentiable. To make the position information differentiable, we map the collage $C$ back to the original history grid using the transpose of the same assignment matrix:
\begin{equation}
    \widetilde V=A^\top C=A^\top A V,
    \qquad
    \widetilde Z=\operatorname{unpatchify}(\widetilde V).
    \label{eq:recollage_scatter}
\end{equation}
This operation accumulates each slot's content at its source positions without a second softmax or column normalization. Positions receiving little assignment weight are attenuated. When assignments are one-hot and select distinct patches, it places the retained patches at their original locations and leaves other positions at zero. Reusing $A$ for both reading and placement couples the selection decision to the reconstruction performance. In this way, gradients can flow through the soft-masked history $\widetilde V$ into the query and key features. No token-selection labels or policy-gradient estimators are required. The conversion of the softmax parameterization to discrete memory is specified in \cref{sec:recollage_prediction}.

\paragraph{Self-supervised learning by reconstruction.}
We provide $\widetilde Z$ through the video diffusion model's inpainting interface and train it to reconstruct the history. Let $Z=E(H)$ denote the clean history latents. Following the flow-matching parameterization, we sample Gaussian noise $\epsilon$ and a noise level $s\in(0,1)$, and construct
\begin{equation}
    \begin{aligned}
        Z_s&=(1-s)Z+s\epsilon,\\
        \mathcal{L}_{\mathrm{rec}}&=
        \mathbb{E}_{H,c,s,\epsilon}\!\left[
            w(s)\left\|D_\theta(Z_s,s;\widetilde Z_\phi,c)-(\epsilon-Z)\right\|_2^2
        \right],
    \end{aligned}
    \label{eq:recollage_reconstruction}
\end{equation}
where $\phi$ denotes the context encoder parameters, $D_\theta$ is the reconstruction model, and $w(s)$ is the loss weighting. We keep the VAE fixed and optimize the context encoder together with LoRA parameters in the pretrained video model. The reconstruction loss propagates through both the collage and its placement weights. It encourages the selector to allocate its limited slots to evidence most useful for recovering the history. 

\subsection{Token collages as memory for future generation}
\label{sec:recollage_prediction}
\begin{figure*}[t]
\centering
\includegraphics[width=\linewidth]{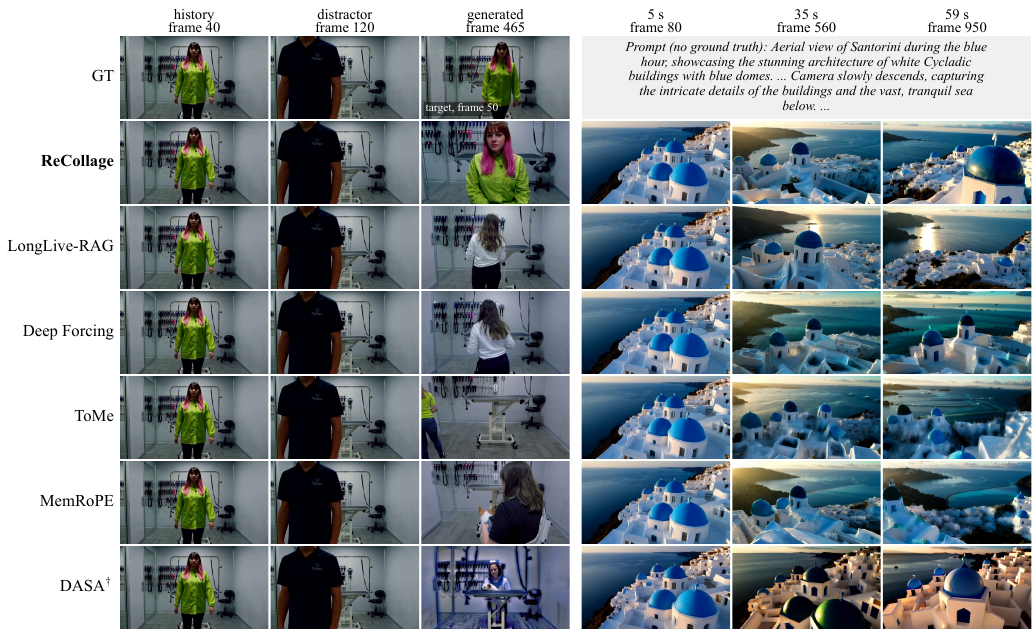}
\caption{\textbf{Autoregressive generation} using LingBot-World~v2~\cite{lingbotworldv2} (left) and LongLive~\cite{yang2026longlive} (right). $^\dagger$Training-free version.}
\label{fig:t2v_qual}
\end{figure*}
Although the context encoder is trained with soft assignments, replacing them with argmax selections at inference barely changes reconstruction quality (see \cref{sec:exp_abl} for details). We therefore deploy the encoder with hard selection for future prediction, and evaluate its usefulness through two supported memory interfaces.
\paragraph{Sparse memory conditioning.}
For each query slot, we select the history patch with the highest assignment weight and remove duplicates:
\begin{equation}
\begin{aligned}
j_i^\star &= \operatorname*{arg\,max}_{1\leq j\leq N} A_{ij},
\qquad
\mathcal{I}=\operatorname{unique}\!\left(\{j_i^\star\}_{i=1}^{B}\right),\\
\mathcal{M}(H) &= \{(v_j,p_j):j\in\mathcal{I}\}.
\end{aligned}
\label{eq:recollage_hard_memory}
\end{equation}
The collage memory $\mathcal{M}(H)$ contains at most $B$ original patches with their source positions. We embed them through the generator's patchify layer, retain associated controls, and concatenate their embeddings with noisy target tokens. Each memory token receives 3D RoPE based on its source coordinates. To adapt the generator to collage memory, we fine-tune it via LoRA, using the conditional flow-matching objective. For more details, please refer to \cref{app:method_details,app:exp_hand}.

\paragraph{Autoregressive KV-cache policy.}
For autoregressive generators with a KV cache, the selector acts as an online retention and eviction policy (see \cref{alg:stream}). After chunk $r$ is generated, its clean latent patches form $N_r$ candidates $\mathcal{N}_r$ with absolute positions $p_j$. The context encoder and selection head produce queries $Q^{(r)}\in\mathbb{R}^{B\times d_k}$ and candidate keys $K_j$, yielding
\begin{equation}
\ell_{ij}=\frac{Q_i^{(r)}K_j^\top}{\tau\sqrt{d_k}},
\qquad i=1,\ldots,B,\quad j\in\mathcal{N}_r.
\label{eq:recollage_stream_logit}
\end{equation}
These logits are computed once and stored. Across rounds, we compare raw logits from the shared head rather than softmax probabilities, whose normalization depends on the candidate pool.

Each query slot selects its highest-scoring token from the previously retained tokens $\mathcal{I}_{r-1}$ and new candidates:
\begin{equation}
j_i^{(r)}=\operatorname*{arg\,max}_{j\in\mathcal{I}_{r-1}\cup\mathcal{N}_r}\ell_{ij},
\qquad
\mathcal{I}_r=\{j_i^{(r)}\}_{i=1}^{B}.
\label{eq:recollage_streaming_memory}
\end{equation}
A token is retained if it wins at least one slot and evicted otherwise, ensuring $|\mathcal{I}_r|\leq B$. Retained tokens preserve their original logits; tokens already covered by the generator's protected sink and recent context $\mathcal{W}_r$ are skipped. Each round encodes $N_r$ candidates and compares at most $B+N_r$ scores per slot, so its cost is independent of total video length.

\section{Experiments}
\label{sec:exp}

We evaluate the KV-cache policy on general and revisit benchmarks for text-to-video generation (\cref{sec:exp_stream}). We then evaluate sparse memory conditioning on natural and padded revisit benchmarks for jointly hand-and-camera-controlled generation (\cref{sec:exp_hand}). \Cref{sec:exp_setup} describes the shared experimental setup, and \cref{sec:exp_abl} presents the ablations.

\subsection{Common setup}
\label{sec:exp_setup}
\begin{table}[t]
\centering
\footnotesize
\setlength{\tabcolsep}{6pt}
\caption{\textbf{Text-to-video revisits} on LingBot-World~v2~\cite{lingbotworldv2} (100 groups). Bold/underline mark best/second-best values. $^\dagger$Training-free version.}
\label{tab:stream}
\begin{tabular}{l ccc}
\toprule
Method & DINO$\uparrow$ & VLM$\uparrow$ & ms/frame$\downarrow$ \\
\midrule
Deep Forcing~\cite{deepforcing} & 0.569 & 1.0 & 243.3 \\
ToMe~\cite{bolya2023tome}         & \underline{0.580} & \underline{2.0} & 263.3 \\
MemRoPE~\cite{memrope}      & 0.556 & 0.0 & 268.8 \\
LongLive-RAG~\cite{longliverag} & 0.563 & 0.0 & 478.2 \\
DASA$^\dagger$~\cite{he2026dynamics} & 0.513 & 1.0 & \textbf{166.5} \\
ReCollage    & \textbf{0.671} & \textbf{60.0} & \underline{241.2} \\
\bottomrule
\end{tabular}
\end{table}

\begin{figure*}[t]
\centering
\includegraphics[width=\linewidth]{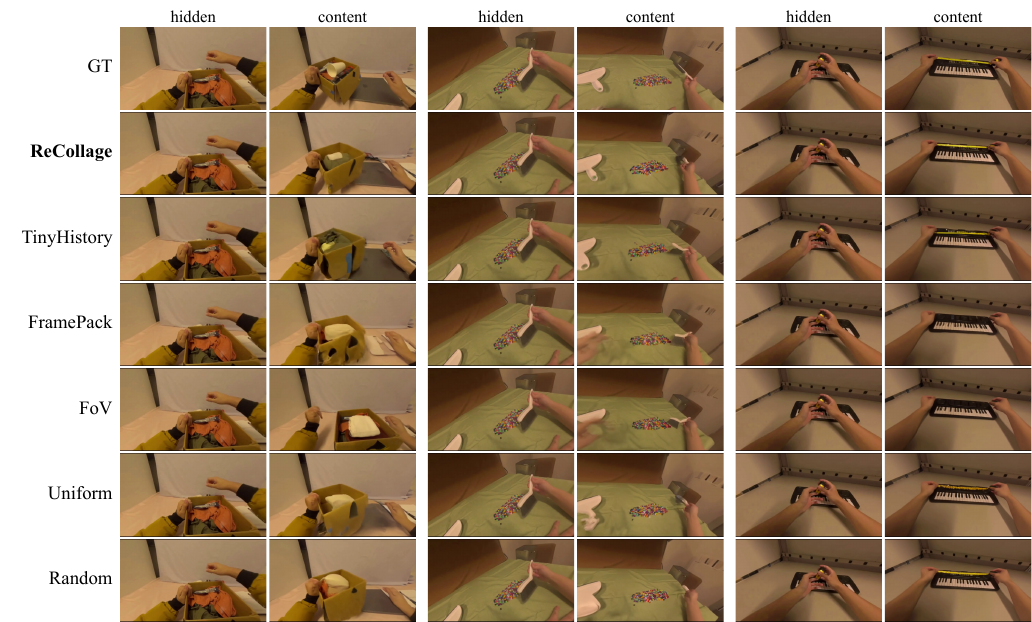}
\caption{\textbf{Hand-controlled revisits} on three EgoDex clips.}
\label{fig:hand_qual}
\vspace{-1em}
\end{figure*}

\begin{table*}[t]
\centering
\footnotesize
\setlength{\tabcolsep}{3.5pt}
\caption{\textbf{Jointly hand-and-camera-controlled generation.}
Padded-history revisit (200 clips) and Natural-history revisit (100 clips).}
\label{tab:hand}
\begin{tabular}{@{}l cc cc ccccccc@{}}
\toprule
& \multicolumn{2}{c}{Padded revisit (200)} & \multicolumn{9}{c}{Natural Revisit (100)} \\
\cmidrule(lr){2-3}\cmidrule(lr){4-12}
Method & VLM$\uparrow$ & DINO$\uparrow$ & VLM$\uparrow$ & DINO$\uparrow$
& \begin{tabular}[c]{@{}c@{}}Temporal\\Flickering$\uparrow$\end{tabular}
& \begin{tabular}[c]{@{}c@{}}Subject\\Consistency$\uparrow$\end{tabular}
& \begin{tabular}[c]{@{}c@{}}Background\\Consistency$\uparrow$\end{tabular}
& \begin{tabular}[c]{@{}c@{}}Motion\\Smoothness$\uparrow$\end{tabular}
& \begin{tabular}[c]{@{}c@{}}Dynamic\\Degree$\uparrow$\end{tabular}
& \begin{tabular}[c]{@{}c@{}}Imaging\\Quality$\uparrow$\end{tabular}
& \begin{tabular}[c]{@{}c@{}}Aesthetic\\Quality$\uparrow$\end{tabular} \\
\midrule
Recency     & 44.2 & 0.742 & 42.0 & 0.729 & \textbf{98.58} & \textbf{91.29} & 94.11 & \textbf{99.23} & 97.00 & 64.22 & 41.03 \\
Uniform     & 56.7 & 0.795 & 80.0 & 0.799 & 98.50 & 90.87 & 94.02 & 99.20 & \textbf{98.00} & 65.23 & 40.88 \\
Random      & 61.0 & 0.807 & 83.3 & 0.800 & 98.52 & 90.90 & 94.04 & 99.21 & 97.00 & 64.77 & 40.89 \\
FoV~\cite{worldplay}         & 73.0 & 0.831 & 73.7 & 0.803 & 98.51 & 90.99 & 93.99 & 99.19 & \textbf{98.00} & \textbf{65.31} & \textbf{41.48} \\
FramePack~\cite{zhang2025framepack}   & 43.7 & 0.740 & 38.3 & 0.704 & 98.57 & 91.13 & \textbf{94.19} & 99.22 & 97.00 & 64.59 & 40.77 \\
TinyHistory~\cite{zhang2026tinyhistory} & 67.7 & 0.814 & 84.7 & 0.806 & 98.52 & 91.22 & 94.16 & 99.18 & \textbf{98.00} & 64.27 & 40.76 \\
ReCollage   & \textbf{78.0} & \textbf{0.842} & \textbf{85.7} & \textbf{0.807} & 98.51 & 90.82 & 93.89 & 99.19 & \textbf{98.00} & 65.03 & 41.16 \\
\bottomrule
\end{tabular}
\end{table*}

\paragraph{Context encoder and reconstruction training.}
The context encoder comprises 6 Transformer blocks matching the backbone's hidden size, followed by the selection head. We fine-tune the backbone via rank-256 LoRA, training one encoder for each task with different training data and slot count. Details are in \cref{app:imp_details}.

\paragraph{Evaluation protocol.}
We first evaluate the KV-cache policy on a text-to-video benchmark following prior work~\cite{deepforcing,longliverag}, but find it offers limited insight into memory retention. To evaluate the effectiveness in maintaining consistency, we construct revisit benchmarks for both text-to-video and hand-and-camera-controlled tasks: relevant content appears in the history, leaves the view, and must be recovered during generation. Within each benchmark, all methods use the same backbone, controls, and history, with memory representations and interfaces adapted to each.

\subsection{Auto-regressive KV-cache policy}
\label{sec:exp_stream}

\paragraph{Setting.}
We train the encoder by reconstruction with Wan2.2-Fun-5B-InP~\cite{wanfuncontrol} on MiraData~\cite{miradata}, OpenVid~\cite{openvid}, and videos generated by MiniMax H3~\cite{minimaxh3}. We evaluate two settings. For general autoregressive text-to-video generation, we follow LongLive-RAG~\cite{longliverag} and Deep Forcing~\cite{deepforcing}: each method generates 30\,s, 60\,s, and 120\,s videos for 128 MovieGenBench~\cite{moviegen} prompts with LongLive~\cite{yang2026longlive}, a Wan2.1-1.3B model tuned on long rollouts; results with Causal Forcing~\cite{zhu2026causalforcing} are in \cref{app:exp_stream}. For revisit generation, each test history contains 81 frames of a subject, 81 frames of a distractor, and 243 frames of slow forward camera motion (405 frames in total); each method then generates 84 frames with LingBot-World v2~\cite{lingbotworldv2}, prompted to recall the original subject. ReCollage uses the autoregressive memory policy of \cref{sec:recollage_prediction}.

\paragraph{Baselines.}
We compare ReCollage with methods that support KV-cache policy: DASA~\cite{he2026dynamics}, Deep Forcing~\cite{deepforcing}, ToMe~\cite{bolya2023tome}, MemRoPE~\cite{memrope}, and LongLive-RAG~\cite{longliverag} (sink=1, memory=6, total=14 latent frames; 1{,}508 tokens/frame). DASA releases only a training-free version, without the weights of its distillation stage, so we evaluate this training-free version (marked with $^\dagger$).

\paragraph{Metrics.}
For general generation, we report VBench-Long~\cite{huang2024vbench,huang2025vbenchpp} metrics and their average rank, following LongLive-RAG~\cite{longliverag}. Since these metrics do not capture revisit consistency, for revisit generation we compare generated subject crops with target crops using DINO~\cite{caron2021dino}, and report a VLM consistency score following TinyHistory~\cite{zhang2026tinyhistory} together with the per-frame generation time. Claude-Fable-5.1~\cite{anthropic2026fable} compares shuffled, method-anonymous outputs with reference frames of the target and the distractor, checking whether a person returns and whether their appearances match the target. The VLM score is the percentage of groups passing both checks. 

\paragraph{Results.}
ReCollage achieves the highest target similarity (DINO) and the VLM score on the revisit benchmark (\cref{tab:stream}). ToMe ranks second in DINO but gets a poor score in VLM, suggesting plausible appearance without faithful recall. 
Other policies often recover a person with incorrect clothing or facial details, failing the identity check and yielding near-zero VLM scores (\cref{fig:t2v_qual}).
On the general benchmark with LongLive (\cref{tab:stream_general}), ReCollage achieves the best average rank at all three lengths (2.33, 2.50, and 2.17 at 30\,s, 60\,s, and 120\,s; tied with DASA at 60\,s), showing that it improves recall without compromising overall generation quality.

\subsection{Sparse memory conditioning}
\label{sec:exp_hand}
\begin{table*}[t]
\centering
\footnotesize
\setlength{\tabcolsep}{4pt}
\begin{minipage}[b]{0.525\textwidth}
\centering
\caption{\textbf{Soft versus hard selection} in reconstruction. The 1{,}620-slot hand-and-camera-controlled encoder reconstructs 100 81-frame EgoDex clips from the soft-masked video and the argmax-selected video (\cref{eq:recollage_hard_memory}).}
\label{tab:softhard}
\begin{tabular}[b]{l cccc}
\toprule
Soft/hard & PSNR$\uparrow$ & SSIM$\uparrow$ & LPIPS$\downarrow$ & DINO$\uparrow$ \\
\midrule
Soft ($A^\top AV$) & \textbf{25.94} & \textbf{0.945} & 0.136 & 0.946 \\
Hard (argmax)      & 25.74 & 0.944 & \textbf{0.127} & \textbf{0.951} \\
\bottomrule
\end{tabular}
\end{minipage}\hfill
\begin{minipage}[b]{0.465\textwidth}
\centering
\caption{\textbf{Ablations.}}
\label{tab:abl}
\vspace{-0.5em}
\begin{tabular}[b]{l cc cc}
\toprule
& \multicolumn{2}{c}{Hand-controlled} & \multicolumn{2}{c}{Text-to-video} \\
\cmidrule(lr){2-3}\cmidrule(lr){4-5}
Variant & DINO$\uparrow$ & VLM$\uparrow$ & DINO$\uparrow$ & VLM$\uparrow$ \\
\midrule
1620 slots, one-shot   & \textbf{0.826} & \textbf{82.0} & 0.697 & 51.0 \\
1620 slots, chunk-wise & 0.820 & 80.7 & \textbf{0.705} & \textbf{58.0} \\
1620 slots, w/o pos.  & 0.766    & 65.7   & -- & -- \\
\bottomrule
\end{tabular}
\end{minipage}
\end{table*}

\paragraph{Setting.}
We train a 1{,}620-slot encoder by reconstruction on EgoDex~\cite{hoque2025egodex} and ARCTIC~\cite{fan2023arctic} using Hand2World~\cite{wang2026hand2world}, then fine-tune the generator via sparse memory conditioning (\cref{sec:recollage_prediction}). The test clips form two groups: natural revisit and padded revisit. For the natural revisit, an object is visible in the history, absent from the first target frame, and reappears later; each clip has 81--321 history frames and 81 target frames at 16 fps. The second group extends the 81-frame histories of such clips to 321 frames, placing each at a random position between repeated copies of its first frame and of the target's first frame. Informative content thus occupies roughly one quarter of the history at an unknown location, testing whether a method can locate and retain unevenly distributed information. With modest camera motion, revisits mainly test object appearance and state recovery during hand--object interactions. 

\paragraph{Baselines.}
Under matched memory budgets, we compare against baselines adapted through training to use memory, including FoV~\cite{worldplay}, TinyHistory~\cite{zhang2026tinyhistory}, and FramePack~\cite{zhang2025framepack}, alongside rule-based methods using the same interface as ReCollage: Uniform, Random, and Recency.

\paragraph{Metrics.}
We report VBench~\cite{huang2024vbench} metrics for overall video quality, including temporal flickering, subject consistency, background consistency, motion smoothness, dynamic degree, imaging quality, and aesthetic quality (\cref{tab:hand}). However, these dimensions neither capture revisit consistency nor clearly distinguish the methods. We therefore measure revisit consistency with two scores: target-region DINO, the DINO~\cite{caron2021dino} CLS cosine similarity to ground truth computed inside the target region, and a VLM consistency score similar to \cref{sec:exp_stream}. Please refer to \cref{app:exp_hand} for details.

\paragraph{Results.}
ReCollage leads DINO and VLM scores on both revisit sets, with modest gains on natural histories and substantially larger gains on padded histories. This advantage highlights its ability to retain informative content across sparse and unevenly distributed histories.
Recency and FramePack rank last as recency-biased retention weakens access to earlier content.
\Cref{fig:hand_qual} shows FoV struggling with object-state changes under limited camera motion and TinyHistory misremembering appearance and position; ReCollage preserves both through informative token retention.

\subsection{Ablation study}
\label{sec:exp_abl}

\paragraph{Soft versus hard selection.}
Reconstruction training uses the soft assignments of \cref{eq:recollage_selection}, whereas video prediction uses its argmax \cref{eq:recollage_hard_memory}. \Cref{tab:softhard} compares the two on 100 81-frame EgoDex clips: reconstructing from the argmax tokens instead of the soft-masked video lowers PSNR by 0.2\,dB, but improves LPIPS from 0.136 to 0.127 and DINO from 0.946 to 0.951. 
Hard selection achieves comparable quality, supporting its use at inference.
We conjecture that the small PSNR loss stems from the residual softness of the assignments, which averages a few neighboring patches into a slightly smoother but less faithful token.

\paragraph{Chunk-wise versus one-shot selection.}
Chunk-wise selection encodes each chunk once without re-encoding memory (\cref{eq:recollage_streaming_memory}). Compared with one-shot encoding, DINO remains stable, while VLM drops from 82.0 to 80.7 on 100 Egodex clips for hand-controlled padded revisit tasks. Autoregressive revisits generation improves in VLM (51.0$\to$58.0), with higher DINO (0.697$\to$0.705) on 100 test cases. Both tasks use the same encoder trained on Egodex. This gain may reflect reduced length extrapolation: training clips span at most 321 frames, and few approach that length, whereas one-shot inference encodes up to 470 frames. Chunk-wise selection sidesteps this mismatch by keeping each encoding within the training length. For more ablation studies, please refer to \cref{app:ablation}.

\paragraph{Source-position preservation.}
Removing source-position information by feeding the collage directly to the generator reduces VLM consistency from 82.0 to 65.7 (\cref{tab:abl}) and produces nearly identical spatial and temporal selection profiles across videos (see \cref{tab:layout}). This supports the role of collage-and-scatter in learning content-adaptive memory selection.
\section{Conclusion and limitations}
ReCollage learns content-adaptive selection of native VAE tokens through self-supervised reconstruction and differentiable collage-and-scatter operations that preserve source positions. Assignments sharpen during training, supporting reconstruction as effective supervision for memory selection. The frozen selector supports sparse memory conditioning and an autoregressive KV-cache policy, improving recall after prolonged distractions or repetition across two generation tasks under matched budgets. 
ReCollage has three main limitations. First, the slot count is fixed during training and cannot automatically expand or shrink with historical content. Second, reconstruction preserves history without knowing future information needs, motivating retrieval integration for query-dependent recall. Third, training-free integration is limited by autoregressive models' ability to exploit sparse history, which they have not been explicitly trained to consume. For example, we observe that LingBot-World v2 can fail to faithfully recover an early view during a later revisit, even when the full history is in its KV cache (see \cref{fig:lingbot_limit}). A promising direction is to fine-tune a bidirectional teacher with ReCollage memory, then adapt and distill it into a memory-conditioned autoregressive generator using approaches such as Self Forcing~\cite{huang2025selfforcing} or Causal Forcing~\cite{zhu2026causalforcing}. We leave adaptive slot budgets, retrieval integration, and memory-conditioned training and distillation to future work.

{
    \small
    \bibliographystyle{ieeenat_fullname}
    \bibliography{main}
}

\clearpage
\onecolumn
\appendix
\crefalias{section}{appendix}
\crefalias{subsection}{appendix}
\crefalias{subsubsection}{appendix}
\crefname{appendix}{Appendix}{Appendices}
\Crefname{appendix}{Appendix}{Appendices}
\addtocontents{toc}{\protect\setcounter{tocdepth}{2}}
\begin{center}
{\Large\bf Appendix}
\end{center}

\section*{Overview}

\makeatletter
\@starttoc{toc}
\makeatother

\section{Method details}
\label{app:method_details}
To adapt the generator to sparse histories, we fine-tune it via LoRA, using the conditional flow-matching objective, as shown below:

\begin{equation}
\mathcal{L}_{\mathrm{pred}}(\psi)
=\mathbb{E}_{H,Y,c,s,\epsilon}\!\Big[
w(s)\big\|
G_\psi(Y_s,s;\mathcal{M}(H),c)-(\epsilon-Y_0)
\big\|_2^2
\Big],
\label{eq:recollage_prediction}
\end{equation}
where $Y_0=E(Y)$, $Y_s=(1-s)Y_0+s\epsilon$, and $\psi$ denotes the trainable LoRA parameters. The loss is evaluated only on the predicted segment.

We detail the autoregressive memory policy of \cref{sec:recollage_prediction} in \cref{alg:stream}.

\begin{algorithm*}[!h]
\caption{ReCollage as a training-free streaming memory policy}
\label{alg:stream}
\begin{algorithmic}[1]
\Require frozen context encoder with $B$ query slots
\State $\mathcal{I}_0\gets\emptyset$
\For{chunk $r=1,2,\ldots$}
    \State encode chunk $r$; obtain $\{Q^{(r)}_{i}\}^{B}_{i=1}$ and $\{K^{(r)}_{j}\}^{N_r}_{j=1}$
    \State $\ell_{ij}\gets Q^{(r)}_iK_j^{(r)\top}/(\tau\sqrt{d_k})$ for all $i$ and $j$; store \Comment{new candidates are scored once}
    \State $j_i^{(r)}\gets\argmax_{j\in\mathcal{I}_{r-1}\cup\mathcal{N}_r}\ell_{ij}$ for $i=1,\ldots,B$ \Comment{retained logits are reused}
    \State $\mathcal{I}_r\gets\{j_i^{(r)}\}_{i=1}^{B}$; retain logits only for tokens in $\mathcal{I}_r$ \Comment{eviction}
    \State $n_j\gets|\{i:j_i^{(r)}=j\}|$ and $s_j\gets\max_i\ell_{ij}$ for $j\in\mathcal{I}_r$
    \State $\mathcal{M}_r\gets$ tokens of $\mathcal{I}_r\setminus\mathcal{W}_r$ in decreasing $(n_j,s_j)$ order, up to $M$ generator tokens
    \State generate chunk $r{+}1$ attending to the KV of sink $\Vert$ $\mathcal{M}_r$ $\Vert$ recent
\EndFor
\end{algorithmic}
\end{algorithm*}

\section{Experiments}
\label{app:imp_details}
\paragraph{Context encoder and reconstruction training.}
The context encoder consists of patch-embedding layers and 6 Transformer blocks with the hidden size of the backbone, followed by the selection head. For generators using the Wan2.2 VAE~\cite{wan2025}, the patch-embedding layer is initialized from the patch-embedding layer (from 48 to 3072 channels) of the Wan2.2-5b backbone and frozen. History latents compressed by the Wan2.2 VAE~\cite{wan2025} (48 channels, $16\times$ spatial and $4\times$ temporal compression) are patchified by the patch-embedding layer. For generators using the Wan2.1 VAE, the patch-embedding layer is initialized from the patch-embedding layer (from 16 to 1536 channels) of the wan2.1-1.3b backbone and frozen. History latents compressed by the Wan2.1 VAE~\cite{wan2025} (16 channels, $8\times$ spatial and $4\times$ temporal compression) are patchified by this patch-embedding layer and further processed by another trainable patch-embedding layer (downsamples by 2x2, from 1536 to 3072 channels). After processing by the patch-embedding layers, these outputs are concatenated with the query slots and sent to the following transformer blocks and the selection head. The query slots are arranged on a 2-D grid with a rotary embedding over slot positions. The temporal rotary embedding of the history videos is normalized to a fixed length (from 0 to 81) so that clips of different durations share one positional range. In the selection head, the temperature of the softmax is $\tau=1$. The soft-masked history $\widetilde Z$ output by the context encoder enters through the backbone's inpainting channels with an all-zero mask, and the backbone (the Wan2.2-5b) is adapted by LoRA (rank 256) as the reconstruction model $D_\theta$. Optimization uses AdamW with a learning rate of $10^{-4}$ and 48 clips per step on 4 GPUs. We train the encoder for the jointly hand-and-camera-controlled and text-to-video tasks, respectively. They differ in training data and slot count, and we freeze them after training for downstream tasks. 

\emph{Hand-controlled} (\cref{sec:exp_hand}): $B=30\times54=1{,}620$ slots, trained for 500 steps on EgoDex~\cite{hoque2025egodex} and ARCTIC~\cite{fan2023arctic} clips of 41--321 frames at 16\,fps and 480p with the Wan2.2-Fun-5B-Control backbone of Hand2World~\cite{wang2026hand2world}.

\emph{Text-to-video} (\cref{sec:exp_stream}): $B=45\times54=2{,}430$ slots, trained for 600 steps on text-captioned clips of up to 321 frames from OpenVid~\cite{openvid}, MiraData~\cite{miradata} and videos synthesized by MiniMax H3~\cite{minimaxh3}, with the Wan2.2-Fun-5B-InP backbone as $D_\theta$. Because the autoregressive generators we choose to deploy on operate on Wan2.1 latents, this encoder receives the latents compressed by the Wan2.1 VAE. In the selection head, the values scattered back for reconstruction remain Wan2.2 latents. At inference, it therefore selects directly from the generator's supported latents.

\subsection{Sparse memory conditioning}
\label{app:exp_hand}

\paragraph{Setting.}
Both test sets are built from the EgoDex~\cite{hoque2025egodex} test split at 16\,fps. Each clip has an 81-frame target whose first frame does not show the revisited content (it is occluded by the arm or a held object, or out of view), and the content returns later in the target. We find candidates using Claude-Opus-5.5~\cite{anthropic2026opus55}, which uses a DINO-feature scanner over the 610 test videos that are long enough, and we verify every accepted clip by hand.

\emph{Natural revisit} (100 clips): the content is visible during part of the history (usually more than half of the duration) and has disappeared by the first target frame; each clip uses the shortest history that still contains the content, which gives 81--321 history frames.

\emph{Padded revisit} (200 clips): the 81-frame history shows the content and is extended to 321 frames with copies of its first frame and of the first target frame. In the first 100-clip set, the real history comes first, followed by copies of the first target frame; in the second 100-clip set, it appears at a random position between the two types of copies. The informative frames thus occupy a quarter of the history at an unknown position.

\paragraph{Memory interface.}
We use the sparse memory conditioning of \cref{sec:recollage_prediction}. The frozen 1{,}620-slot encoder selects at most 1{,}620 unique history tokens by argmax (\cref{eq:recollage_hard_memory}). Each selected token is embedded by the generator's own patch embedding together with its hand-control latent and the camera embedding of its frame, keeps its source spatial position, and its time is mapped linearly to $[-81,-1]$, with the last history frame at $-1$; history tokens use timestep 0 in the denoising process. We fine-tune the generator $G_\psi$ (\cref{eq:recollage_prediction}) with LoRA initialized from the Hand2World control LoRA, for 500 steps with 48 clips per step, on EgoDex (and 5\% ARCTIC) clips with 45--321 history frames and 81 target frames. At inference, all methods use classifier-free guidance on the history with scale 3.0.

\paragraph{Baselines.}
All baselines use the same generator, training data, LoRA initialization, and schedule, a budget of 1{,}620 history tokens, and are fine-tuned with their own history representation. \emph{Uniform} takes 1{,}620 history tokens on an evenly spaced grid along time, height, and width, and \emph{Random} draws 1{,}620 tokens uniformly at random; both use the token interface of ReCollage. \emph{FoV} and \emph{Recency} condition on four whole latent frames ($4\times405=1{,}620$ tokens), placed at the four temporal positions immediately preceding the target: FoV retrieves the frames whose camera view overlaps most with the target camera, following the retrieval of HY-WorldPlay~\cite{worldplay}, and Recency keeps the last four. \emph{FramePack}~\cite{zhang2025framepack} keeps every history latent but merges older ones with larger blocks of $1$, $2$, $4$, and $8$ tokens per side in space and time, newest first, within the budget; a merged token is the mean of the token embeddings in its block and uses the mean rotary factor of the block. \emph{TinyHistory}~\cite{zhang2026tinyhistory} encodes a 321-frame canvas with its low- and high-resolution branches into a $9\times10\times18=1{,}620$-token grid and follows its two-stage training: reconstruction pre-training for 800 steps, then prediction fine-tuning with the encoder unfrozen; on natural revisits, its history is resampled to its 321-frame canvas. All the baselines are trained on their own memory interfaces via the same training settings before conducting the evaluation.

\paragraph{Metrics.}
\emph{Target-region DINO}: each clip carries a box around the revisited content, given by the Claude-Fable-5.1~\cite{anthropic2026fable} scanner and checked by hand. Over the target frames after the content returns, the box is cropped from the generated and the ground-truth frames; both crops are resized to $224\times224$, and we average the cosine similarity of their DINO ViT-S/16~\cite{caron2021dino} CLS features. We use target-region DINO because full-frame metrics are dominated by the background and the hand trajectory, so that a plausible but wrong object scores almost as well as the correct one.

\emph{VLM consistency score}: following TinyHistory~\cite{zhang2026tinyhistory}, blind judges of Claude-Fable-5.1~\cite{anthropic2026fable} see, for each clip, a reference row (a history frame showing the content, and the ground-truth target at the return frame, at the midpoint between the return and the last frame, and at the last frame), followed by one row per method at the same three instants, shuffled and anonymized. For every row they answer whether the content reappears (G) and, if so, whether its appearance (color, texture, shape, printed text and patterns; Q1), its state (open or closed, orientation, visible side, judged on the majority of the three frames; Q2), and its layout (position and size; Q3) match the ground truth; hallucinated objects are recorded but not scored. The row score is $G\cdot(Q_1+Q_2+Q_3)/3$ and a method's score is its mean over clips, times 100. Each set is judged in a single session with all methods on the same sheets (20 judges for padded and 13 for natural revisits), and a blind re-judgment of a sample by a separate judge is used for calibration.

\emph{VBench}~\cite{huang2024vbench}: the seven dimensions of \cref{tab:hand}, which do not depend on a text prompt, computed with the official implementation.

\paragraph{Results.}
\Cref{tab:hand} reports the results. On padded revisits, ReCollage leads both scores (VLM 78.0, DINO 0.842), ahead of FoV (73.0, 0.831) and TinyHistory (67.7, 0.814), while Recency and FramePack, whose budgets concentrate on the latest frames, fall to around 44 in VLM: the informative quarter of the history is missed unless the memory can locate it. On natural revisits, where no copied frames dilute the history, the stronger methods are close (ReCollage 85.7, TinyHistory 84.7, Random 83.3), and FoV drops to 73.7: with little camera motion, the relevant change is the state of an object rather than a viewpoint, which camera-based retrieval cannot see. The VBench dimensions vary by about one point or less across methods, i.e.\ they measure frame quality and temporal smoothness rather than memory. \Cref{fig:hand_qual} shows representative revisits: TinyHistory's fixed temporal grid brings objects back with the wrong appearance and position, whereas ReCollage, which copies native tokens, preserves them.

\subsection{Auto-regressive KV-cache policy}
\label{app:exp_stream}

\paragraph{Revisit benchmark.}
Claude-Fable-5.1 writes, for each of 100 test groups, the prompts of four segments: a person in a scene (the target), a different person in the same scene (the distractor), the empty scene, and the recall. MiniMax H3~\cite{minimaxh3}, a first-and-last-frame video model, synthesizes the target and distractor segments (81 frames each). The first 42 latents (165 frames, the target and the distractor) are teacher-forced into LingBot-World~v2~\cite{lingbotworldv2}; the model then generates the empty scene itself while the camera moves forward (frames 181--388, with a $\sin^2$ speed profile whose peak step is drawn per group uniformly from $[0.25,0.5]$) and holds still for one second (frames 389--404), for a 405-frame prefix. From then on, the recall prompt asks the original person to come back without describing their appearance, and each method generates the 84-frame recall window (frames 405--488). Prompts are switched per segment (target, distractor, empty scene, respectively), so that the cached keys of every segment are written under the prompt that produced it. All runs use seed 42.

\paragraph{General benchmark.}
Following LongLive-RAG~\cite{longliverag}, every method generates a video for each of the 128 MovieGenBench~\cite{moviegen} prompts, with seed $42{,}000+i$ for prompt $i$. The main paper uses LongLive~\cite{yang2026longlive} (Wan2.1-1.3B with its rank-256 LoRA, four steps) at 30\,s, 60\,s, and 120\,s (120, 240, and 480 latents). We repeat the 60\,s setting (957 frames, 240 latents) with the chunk-wise four-step Causal Forcing generator~\cite{zhu2026causalforcing} (Wan2.1-1.3B, the checkpoint that LongLive-RAG uses), keeping the prompts, seeds, window, memory budgets, and encoder. 

\paragraph{Memory interface.}
ReCollage runs the encoder via the autoregressive KV-cache policy of \cref{alg:stream}: each new chunk of 4 latents (with one latent of overlap) is encoded once, and the retained tokens fill a budget of 6 latent frames in rank order. The attention window has 14 latents: 1 sink, the memory, 4 recent latents, and the 3 latents being generated; the memory tokens are grouped by count into 6 temporal buckets that take the 6 temporal positions between the sink and the recent latents.

\paragraph{Baselines.}
All baselines are training-free, use their official settings, and share the 14-latent window with 1 sink latent. \emph{Deep Forcing}~\cite{deepforcing} keeps 6 latents of tokens selected by the attention of the recent queries and 7 recent latents; \emph{ToMe}~\cite{bolya2023tome} merges the tokens of the middle 6 latents by bipartite matching of their keys, with size-weighted averaging, and keeps 7 recent latents; \emph{MemRoPE}~\cite{memrope} keeps a long- and a short-term EMA memory frame ($\alpha=0.01$ and $0.1$) and 8 recent latents; \emph{LongLive-RAG}~\cite{longliverag} retrieves 6 evicted frames by the cosine similarity of its autoencoder descriptors, excluding the 5 most recent, and keeps 7 local latents; \emph{DASA}~\cite{he2026dynamics} compresses its rolling buffer by the similarity of adjacent frames (layer-wise threshold from 0.8 to 0.3, refresh age 6) and processes only dynamic tokens in the intermediate denoising steps ($\gamma=0.9$), with the configuration of its LongLive release; its distillation stage is not used, as no distilled weights are released. The tables mark this training-free version with $^\dagger$. On LingBot-World~v2, a latent frame has $29\times52=1{,}508$ tokens.

\paragraph{Metrics.}
\emph{DINO}: in every frame of the recall window, the returning person is segmented as the largest connected component of the difference to the median of the video's own last second before the recall (frames 389--404); the crop is embedded with DINO ViT-B/16~\cite{caron2021dino} (CLS) and compared with crops of the target from the teacher-forced content segment, and we report the mean best cosine ($\cos_t$).

\emph{VLM consistency score}: each group yields two sheets with a reference row (two frames of the target and two of the distractor) and one row per method (frames 425, 455, and 485 of the recall window), shuffled and anonymized. The judges answer whether a person clearly re-enters in at least one of the three frames (G; anyone counts) and whether the returning person matches the target (Q1): same clothing color and style, and same hair color or style when distinctive; a partial match, or a view in which the decisive clothing cannot be seen, scores 0, and if several people appear, one match suffices. Leakage of the distractor and scene hallucinations are recorded but not scored. A group scores $G\cdot Q_1$ and a method's score is the percentage of groups passing both. 20 judges share the 100 groups; four groups re-judged blind by a separate judge agree on all 20 rows. 

\emph{General quality}: VBench-Long~\cite{huang2024vbench,huang2025vbenchpp} subject and background consistency, motion smoothness, dynamic degree, aesthetic and imaging quality, and their average rank computed from unrounded values, as in LongLive-RAG~\cite{longliverag}.

\paragraph{Results.}
\Cref{tab:stream} in the main paper reports the revisit benchmark, and \cref{tab:stream_cf} the general benchmark with Causal Forcing. ReCollage obtains the highest target similarity (DINO 0.671 against 0.513--0.580) and a VLM score of 60.0 against at most 2.0. On the general benchmark with Causal Forcing, ReCollage has the best average rank (2.17), ranking first in motion smoothness, dynamic degree, and aesthetic quality; DASA is the fastest but ranks last (5.17), because under the training-free setting, skipping static tokens freezes motion over 60\,s (dynamic degree 39.27 against 80.99--90.05) and degrades imaging quality in the second half of the videos, the same phenomenon observed in their paper. Qualitatively, other KV-cache policies bring back \emph{a} person in the right place with the wrong clothing or face (\cref{fig:t2v_qual}).

\paragraph{Why the baselines score near zero on the VLM measure.}
The VLM score is the product of the gating answer and the appearance answer. The gate passes for 97--100\% of the groups with every policy, i.e.\ each of them brings a person back into the scene when the prompt asks for it; the appearance question, however, passes for at most 2 of 100 groups (Deep Forcing 1, ToMe 2, MemRoPE 0, LongLive-RAG 0, DASA 1, against 60 for ReCollage), so the product nearly vanishes. The failure is not an absent subject but a substituted one. By the time of the recall prompt, the target has been out of view for more than 320 frames, far beyond the 14-latent window, and what each policy keeps instead does not carry the target's identity: Deep Forcing keeps the tokens that recent queries attend to and evicts a token after 7 selections, so its memory reaches back only a few seconds (about 26 latents at the recall of the group in \cref{fig:probe_keep}); ToMe merges similar tokens, so the few target tokens are absorbed into the dominant scene tokens; MemRoPE summarizes evicted chunks into two EMA frames of whole-frame means, which carry no spatial structure; LongLive-RAG retrieves by similarity to the current, empty scene; and DASA keeps the tokens that change between adjacent frames within its rolling window, while copying static tokens adds scene hallucinations. \Cref{fig:probe_keep} shows where the memories of ReCollage and of several baselines come from at recall, for one group of the static-camera version of this benchmark.

\begin{table*}[t]
\centering
\footnotesize
\setlength{\tabcolsep}{5pt}
\caption{\textbf{Auto-regressive text-conditioned generation with Causal Forcing}~\cite{zhu2026causalforcing} on the general benchmark (128 MovieGenBench prompts, 60\,s, i.e.\ 240 latents), with the window and budgets of \cref{tab:stream_general}. Bold/underline mark best/second-best values. Avg. Rank is averaged over the six VBench-Long metrics and computed from unrounded metric values. $^\dagger$Training-free version.}
\label{tab:stream_cf}
\begin{tabular}{l ccccccc}
\toprule
Method & Subject$\uparrow$ & Background$\uparrow$ & Motion$\uparrow$ & Dynamic$\uparrow$ & Aesthetic$\uparrow$ & Imaging$\uparrow$ & Avg. Rank$\downarrow$ \\
\midrule
Deep Forcing~\cite{deepforcing} & \textbf{95.20} & \underline{95.48} & 96.26 & 84.84 & 54.73 & 67.07 & 3.67 \\
ToMe~\cite{bolya2023tome}         & 94.72 & 95.34 & 96.31 & 80.99 & 54.89 & 67.08 & 4.50 \\
MemRoPE~\cite{memrope}      & \underline{94.94} & 95.40 & 96.53 & \underline{89.53} & 54.89 & \textbf{68.32} & \underline{2.33} \\
LongLive-RAG~\cite{longliverag} & 94.84 & 95.34 & \underline{96.54} & 89.14 & \underline{55.16} & \underline{68.16} & 3.17 \\
DASA$^\dagger$~\cite{he2026dynamics} & 94.35 & \textbf{95.50} & 96.24 & 39.27 & 51.65 & 61.81 & 5.17 \\
ReCollage    & 94.93 & 95.35 & \textbf{96.72} & \textbf{90.05} & \textbf{55.52} & 68.11 & \textbf{2.17} \\
\bottomrule
\end{tabular}
\end{table*}

\paragraph{Results with LongLive.}
\Cref{tab:stream_general} in the main paper reports the general benchmark with LongLive. Unlike Causal Forcing, which is trained on 5\,s clips, LongLive is tuned on long rollouts and stays stable up to 120\,s with every policy: at every length, subject and background consistency vary by at most 0.3 points across methods, and motion smoothness by at most 0.43. At 30\,s, ReCollage has the best average rank (2.33); it ranks first in subject and background consistency (97.82 and 96.85) and second, behind LongLive-RAG, in dynamic degree and imaging quality, and its dynamic degree exceeds that of Deep Forcing, ToMe, MemRoPE, and DASA by 2.0--4.4 points. At 60\,s, ReCollage ties with DASA for the best average rank (2.50); it ranks first in imaging quality (67.86) and second in subject consistency, background consistency, and dynamic degree. Its dynamic degree exceeds that of Deep Forcing, ToMe, and MemRoPE by 6.0--6.4 points and that of DASA by 11.2 points. At 120\,s, ReCollage again has the best average rank (2.17); it ranks first in dynamic degree (46.56) and second in subject and background consistency and in aesthetic and imaging quality. It is thus the only method with the best average rank at all three lengths (tied with DASA at 60\,s). LongLive-RAG ranks first or second in imaging quality and in dynamic degree at every length. Note that it keeps the keys and values of every evicted frame in CPU memory and retrieves from the entire history, so it can bring back any past frame verbatim, which gives it an advantage in recalling earlier content; this store grows linearly with the video (about 0.29\,GB per latent frame, over 130\,GB at 120\,s), whereas the other policies, including ReCollage, keep a fixed budget. With the training-free version of its release, DASA no longer degrades and leads in subject and background consistency, motion smoothness, and aesthetic quality at 60\,s and 120\,s (in motion smoothness and aesthetic quality at 30\,s), but it has the lowest dynamic degree at every length, decreasing from 38.07 at 30\,s to 34.56 at 60\,s and 29.26 at 120\,s, as on Causal Forcing. As mentioned in their paper, skipping static tokens trades motion for consistency.

\paragraph{Generation speed.}
The per-frame times of \cref{tab:stream} are measured on one group of the static-camera version of the benchmark, one method at a time on a dedicated NVIDIA H200 GPU (PyTorch 2.7, bfloat16), with LingBot-World~v2 (14B, four-step, $464\times832$). A chunk generates 3 latents (12 frames) with four denoising forwards and one clean refresh forward that writes the KV cache. We synchronize the GPU around every stage and report median per-chunk times for the runtime breakdown and mean ± standard deviation of per-frame times across the 7 recall chunks.

ReCollage takes 2{,}891\,ms per chunk (denoising 2{,}239, selection 32, refresh 616), with a per-frame time of $241.2\pm1.4$\,ms; its median selection overhead is only 2.7\,ms per frame. Deep Forcing takes 2{,}914\,ms per chunk (denoising 2{,}364, refresh 550), ToMe 3{,}158\,ms (denoising 2{,}582, refresh 576), and MemRoPE 3{,}221\,ms (denoising 2{,}586, refresh 635), with per-frame times of $243.3\pm1.2$, $263.3\pm1.2$, and $268.8\pm1.2$\,ms, respectively. LongLive-RAG takes 5{,}736\,ms per chunk (denoising 4{,}940, retrieval 4, refresh 794), or $478.2\pm1.5$\,ms per frame on average, largely because its implementation copies retrieved frames from CPU memory at every forward pass. DASA is the fastest, taking 1{,}974\,ms per chunk (denoising 1{,}387, refresh 584) and $166.5\pm20.2$\,ms per frame, as its intermediate denoising steps process only dynamic tokens (36\% of the tokens in the benchmark's recall windows).

\subsection{More comparisons}
\label{app:exp_camera}

\paragraph{Setting.}
For camera-controlled generation on LingBot-World~v2, we train the encoder using $B=45\times54=2{,}430$ slots, for 600 steps on DL3DV~\cite{ling2024dl3dv} clips of 41--321 frames with the camera-conditioned Wan2.2-Fun-5B-Control-Camera backbone~\cite{wanfuncontrol}.
We then test the encoder as a training-free memory policy. We use the 100 cases of the HY-WorldPlay~\cite{worldplay} evaluation list (98 first frames of DL3DV~\cite{ling2024dl3dv} test scenes and two other scenes, with their captions as prompts). In every case, the camera turns by $108^\circ$ in 3\,s, turns back in 3\,s, holds still for 17\,s, and turns the same way again (57 cases to the right, 43 to the left) for 429 frames (108 latents). Every method generates the whole video from the first frame with seed 42, so the second turn revisits the views of the first one 23\,s later.

\paragraph{Memory interface.}
The encoder (\cref{app:imp_details}) runs as the autoregressive KV-cache policy of \cref{app:exp_stream} with the same window, budget, and temporal buckets.

\paragraph{Baselines.}
Deep Forcing, ToMe, MemRoPE, and LongLive-RAG, configured the same as in \cref{app:exp_stream}.

\paragraph{Metrics.}
Without ground truth, we measure self-consistency. The camera rotation of every frame is estimated by homography decomposition. Anchor frames at $27^\circ$, $54^\circ$, $81^\circ$, and $108^\circ$ on the first turn are paired with the frames of the second turn at the closest measured rotation (pairs more than $8^\circ$ apart are skipped), and we report the DINOv2 ViT-B/14~\cite{oquab2024dinov2} CLS cosine, PSNR~\cite{huynh2008psnr}, SSIM~\cite{wang2004ssim} (on gray frames), and LPIPS~\cite{zhang2018lpips} (AlexNet) between the two frames, averaged over pairs. The pairs are aligned only up to the measured rotation, so the pixel metrics are low in absolute terms and serve for comparison between methods. \emph{Follow} is measured over the commanded rotation of the second turn. For the VLM score, blind judges see, for each case, one row per method with its three pairs at $27^\circ$, $54^\circ$, and $81^\circ$, shuffled and anonymized, and answer for each pair whether the layout of the revisit matches the first visit (L), whether, given the layout, the appearance matches (A), and whether a new structure appears (N, recorded only). A pair scores $(L+A)/2$, and a method's score is the mean over pairs, times 100. 10 judges share the cases, and 72 pairs re-judged blind agree on 82\% of the answers.

\begin{table*}[t]
\centering
\footnotesize
\setlength{\tabcolsep}{5pt}
\caption{\textbf{Camera-controlled revisits} on LingBot-World~v2 (100 cases). Follow: measured over commanded rotation of the second turn (1 = exact). DINO, PSNR, SSIM, LPIPS: first visit against revisit at matched rotation. New: percentage of revisit pairs with a new structure.}
\label{tab:camera_revisit}
\begin{tabular}{@{}l ccccccc@{}}
\toprule
Method & Follow & DINO$\uparrow$ & PSNR$\uparrow$ & SSIM$\uparrow$ & LPIPS$\downarrow$ & VLM$\uparrow$ & New$\downarrow$ \\
\midrule
Deep Forcing~\cite{deepforcing} & 1.06 & 0.696 & 10.51 & 0.287 & 0.599 & 50.4 & 50.7 \\
ToMe~\cite{bolya2023tome}       & 1.07 & 0.747 & 10.70 & 0.291 & 0.583 & 64.3 & 34.3 \\
MemRoPE~\cite{memrope}          & 1.04 & 0.634 & 9.90 & 0.263 & 0.636 & 26.9 & 70.3 \\
LongLive-RAG~\cite{longliverag} & 1.08 & 0.671 & 10.17 & 0.271 & 0.618 & 32.3 & 69.0 \\
ReCollage                       & 1.10 & \textbf{0.843} & \textbf{11.57} & \textbf{0.313} & \textbf{0.524} & \textbf{86.3} & \textbf{19.0} \\
\bottomrule
\end{tabular}
\end{table*}

\begin{figure*}[t]
\centering
\includegraphics[width=\linewidth]{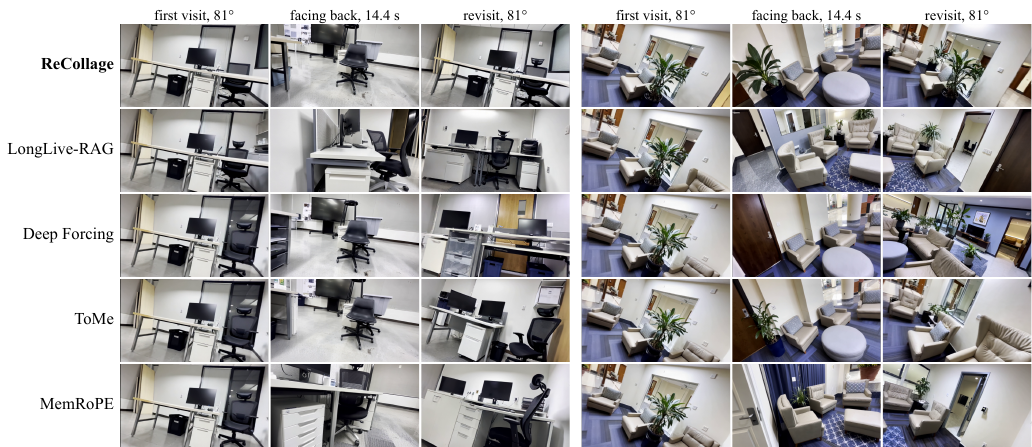}
\caption{\textbf{Camera-controlled revisits} on two of the 100 cases with LingBot-World~v2. Every method generates the whole trajectory from the same first frame; the columns show its own frame at $81^\circ$ on the first turn, a frame of the hold facing the start view again, and its frame at $81^\circ$ on the second turn, 23\,s after the first visit.}
\label{fig:camera_revisit_qual}
\end{figure*}

\paragraph{Results.}
\Cref{tab:camera_revisit} reports the results. All methods follow the camera (1.04--1.10) and the differences lie in the revisited content: ReCollage is best on every consistency measure. Paired over cases, its advantage over each baseline is $+0.7$ to $+1.5$\,dB in PSNR, $+0.02$ to $+0.05$ in SSIM, $-0.06$ to $-0.11$ in LPIPS, and $+0.10$ to $+0.21$ in DINO, and every 95\% bootstrap interval excludes zero. ToMe is the strongest baseline, as averaging keeps the coarse layout, whereas LongLive-RAG and MemRoPE often replace the whole scene, with a new structure in about 70\% of the revisits. \Cref{fig:camera_revisit_qual} shows two cases: ReCollage brings back the desk, monitor, bin, and chair, or the armchairs and the plant, while every baseline revisits a different room.

\begin{figure*}[t]
\centering
\includegraphics[width=\linewidth]{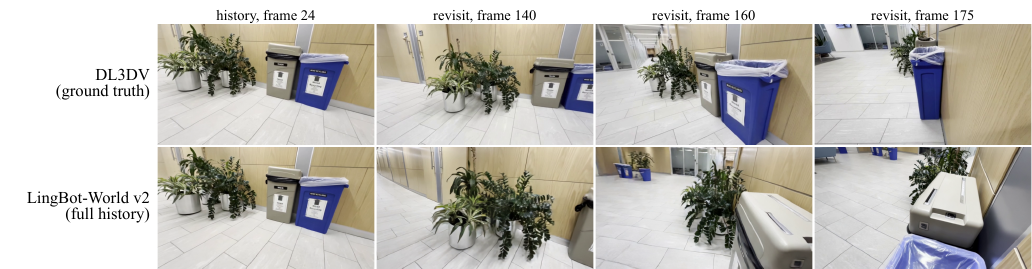}
\caption{\textbf{The generator, not only the memory, limits consistency.} DL3DV scene 3K\_e551e5ed: the first 105 ground-truth frames are teacher-forced into LingBot-World~v2, which then generates along the ground-truth camera path with global attention, i.e.\ with the whole history, including frame 24, in its KV cache. The two bins come back into view at frames 140--175 but are not reproduced.}
\label{fig:lingbot_limit}
\end{figure*}

\paragraph{Limitation: consistency of the generator.}
Selecting the right tokens is necessary but not sufficient for an exact revisit. \Cref{fig:lingbot_limit} shows a DL3DV test scene in which the camera turns away from two bins and later returns to them along its recorded path. We teacher-force the first 105 ground-truth frames into LingBot-World~v2 and let it generate the remaining 84 frames along the ground-truth camera path with global attention, i.e.\ with the entire history, including the frames that show the bins, in its KV cache and no memory policy at all. The model brings back the plants but not the bins, places objects at the wrong position and scale, and drifts away from the recorded view (PSNR to the ground truth 11.9\,dB over the generated frames). Even with the correct scene tokens available, LingBot-World~v2 does not maintain an accurate scene; the camera benchmark above therefore measures self-consistency rather than fidelity, and the consistency any memory policy can reach is bounded by how well the generator exploits the history it is given (\cref{app:limitation}).

\section{Method analysis}
\label{app:exp_analysis}

Nothing in \cref{eq:recollage_reconstruction} requires the assignments to be discrete, so we track during training what the encoder actually learns to do. Every 10 optimization steps we read the assignment matrix $A$ of the encoder on the current training clip and record, per slot, the largest assignment weight, the effective number of source tokens the slot averages over, $1/\sum_j A_{ij}^2$, and the effective number of frames it spreads over (\cref{fig:probe_train}).

\paragraph{Selection sharpens without supervision.}
At initialization, every slot is a near-uniform average: the largest weight is $10^{-3}$, a slot mixes about 7{,}000 source tokens and spreads over all frames of the clip. The slot statistics barely move during the first 100 steps and then sharpen within a narrow window: between steps 100 and 200 the effective number of tokens per slot drops from about 1{,}600 to under 3 and the effective number of frames from the whole clip to about 2, while the mean largest weight rises from 0.03 to 0.56. From step 240 on, the curves plateau at a largest weight of $0.64$ (range 0.52--0.72 over the probed clips), 68\% of slots holding a dominant token and a median of 2.2 effective source tokens per slot; the remaining fluctuations follow the length of the probed clip (6--78 latent frames), longer clips giving slightly softer rows. The assignments therefore converge to near-hard, spatially and temporally local selections, which is what the collage-and-scatter of \cref{sec:recollage_selection} favors: a slot that spreads its weight scatters an attenuated mixture back to many positions, whereas a concentrated slot places one native token at full scale. This is also why the argmax conversion of \cref{eq:recollage_hard_memory} costs little in reconstruction (\cref{tab:softhard}).

\paragraph{What is selected.}
Once sharp, the retained tokens are not a fixed pattern: the per-slot layout differs from clip to clip (cross-clip correlation of the spatial profile 0.19 at the deployed checkpoint; see the following paragraph), the kept tokens cluster on the content rather than on the static background, and on the moments when the content is visible rather than on the padded or empty part of the history (\cref{fig:probe_keep}). The reconstruction objective alone thus produces a content-dependent, near-discrete selection of native tokens, the properties that \cref{sec:app_overview} asks of a memory.

\paragraph{Selection layout across clips and its relation to motion.}
To quantify how much of the selection is content-dependent, we compute for every source token its coverage $c_j=\sum_i A_{ij}$, the expected number of slots that choose it, on six test clips per setting, and summarize it by the statistics of \cref{tab:layout}. 

\emph{Spatial} and \emph{temporal} cross-clip correlation: $c$ is summed over time to give a spatial profile over the $(h,w)$ grid, or over space to give a temporal profile over frames; each is normalized to sum to one, and we report the mean Pearson correlation between the profiles of any two clips. A value near 1 means the encoder places its slots in the same positions or at the same moments whatever the clip shows; a value near 0 means the layout is decided by the clip. 

\emph{Motion}: the per-token Pearson correlation between $c_j$ and $\|v_j-v_{j'}\|$, the change of the token relative to the token at the same position in the previous frame; 

\emph{motion (prior removed)}: the same correlation after regressing out, from both variables, the spatial profile averaged over the other five clips, so that a fixed spatial prior cannot masquerade as a motion preference. 

\emph{Accel.}: the correlation with the second temporal difference of the token, i.e.\ changes in motion. 

\emph{Detail}: the correlation with the local spatial detail of a token, the deviation of its norm from the mean norm of its $3\times3$ spatial neighbors in the same frame. 

\emph{Norm}: the correlation with the token's own norm $\|v_j\|$. All correlations are averaged over the six clips.

\begin{table*}[t]
\centering
\footnotesize
\setlength{\tabcolsep}{4pt}
\caption{\textbf{Selection layout statistics} of the hand-controlled ReCollage encoder (1{,}620 slots) across training steps and inputs, and of the \emph{collage w/o source positions} variant of \cref{app:ablation}; six clips per row. Cross-clip: mean pairwise Pearson correlation of the spatial and temporal coverage profiles between clips (1 = same layout for every clip). Content: per-token Pearson correlation between coverage and the token's motion, motion with the cross-clip spatial prior regressed out ($^{\dagger}$), acceleration, local spatial detail and norm, averaged over clips. Chunk-wise: the 321-frame prefix is encoded in four 81-frame chunks with the chunk-wise rule.}
\label{tab:layout}
\begin{tabular}{@{}l l l cc ccccc@{}}
\toprule
& & & \multicolumn{2}{c}{Cross-clip} & \multicolumn{5}{c}{Content (per-token $r$ with coverage)} \\
\cmidrule(lr){4-5}\cmidrule(lr){6-10}
Encoder & Step & Input & Spatial & Temporal & Motion & Motion$^{\dagger}$ & Accel. & Detail & Norm \\
\midrule
ReCollage & 300 & EgoDex 81f & 0.22 & 0.53 & $+0.24$ & $+0.21$ & $+0.25$ & $+0.07$ & $+0.07$ \\
ReCollage & 400 & EgoDex 81f & 0.25 & 0.52 & $+0.22$ & $+0.20$ & $+0.24$ & $+0.05$ & $+0.07$ \\
ReCollage & 500 & EgoDex 81f & 0.19 & 0.58 & $+0.19$ & $+0.18$ & $+0.21$ & $+0.05$ & $+0.09$ \\
ReCollage & 300 & EgoDex 321f padded & 0.40 & 0.08 & $+0.22$ & $+0.18$ & $+0.23$ & $+0.07$ & $0.00$ \\
ReCollage & 300 & EgoDex 321f padded, chunk-wise & 0.34 & 0.24 & $+0.15$ & $+0.13$ & $+0.15$ & $+0.05$ & $-0.01$ \\
ReCollage & 300 & ARCTIC 81f & 0.13 & 0.35 & $+0.27$ & $+0.26$ & $+0.31$ & $+0.07$ & $+0.08$ \\
\midrule
Collage w/o source positions & 800 & EgoDex 81f & 0.997 & 0.94 & $-0.04$ & $-0.03$ & $-0.01$ & $+0.07$ & $+0.26$ \\
\bottomrule
\end{tabular}
\end{table*}

Three observations follow. First, for the ReCollage encoder, the spatial layout is largely clip-specific at every checkpoint (0.19--0.25), and the temporal layout, which shares a weak prior on short clips (about 0.5), becomes almost entirely clip-specific on 321-frame padded prefixes (0.08), where the informative segment sits at a different position in every clip; the same holds on ARCTIC (0.13 and 0.35). The chunk-wise rule reproduces this behavior with slightly stronger cross-clip agreement (0.34 and 0.24). Second, coverage correlates positively but weakly with motion and acceleration, and the correlation survives removing the spatial prior, so moving regions do receive more slots; the correlations with local detail and token norm are close to zero, so the selector is not simply keeping high-contrast or high-energy patches. Motion is therefore a correlate of what the selector keeps rather than its criterion. Third, the collage without source positions gives the opposite picture on several columns: cross-clip correlations of 0.997 and 0.94, no relation to motion ($-0.04$) and a preference for high-norm tokens ($+0.26$), i.e.\ a fixed layout applied to every clip.

\section{Ablations}
\label{app:ablation}

\begin{table*}[t]
\centering
\footnotesize
\setlength{\tabcolsep}{3.5pt}
\caption{\textbf{Ablations.} Left: the padded-revisit set with randomly placed histories (100 EgoDex clips), with the prediction model and guidance of \cref{app:exp_hand}; PSNR~\cite{huynh2008psnr}, SSIM~\cite{wang2004ssim}, and LPIPS~\cite{zhang2018lpips} are full-frame, and DINO is the target-region DINO of \cref{app:exp_hand}. Right: the static-camera version of the person-recall benchmark of \cref{app:exp_stream} (100 groups; the empty scene is a 243-frame hold on the last frame), with the hand-controlled encoders as the LingBot-World~v2 policy; $\cos_t$: DINO similarity to the target; Margin: over the distractor; Correct: fraction of subject frames closer to the target than to the distractor. w/o pos.: the collage is fed to the generator without scattering, i.e.\ without source positions; w/o control: the encoder is trained without the reconstruction control inputs; w/o shared $A$: the collage is scattered back by a separately learned assignment matrix $S$ ($S^\top AV$), and the memory is picked by the argmax of $A$ or of $S$ (chunk-wise). $^\dagger$5{,}000 learned embeddings through a dedicated context branch, with a 1.3B backbone.}
\label{app:tab_abl}
\begin{tabular}{@{}l ccccc cccc@{}}
\toprule
& \multicolumn{5}{c}{Hand-controlled} & \multicolumn{4}{c}{Text-to-video} \\
\cmidrule(lr){2-6}\cmidrule(lr){7-10}
Variant & PSNR$\uparrow$ & SSIM$\uparrow$ & LPIPS$\downarrow$ & DINO$\uparrow$ & VLM$\uparrow$ & DINO$\uparrow$ & Margin$\uparrow$ & Correct$\uparrow$ & VLM$\uparrow$ \\
\midrule
1620 slots, one-shot             & \textbf{22.63} & \textbf{0.855} & \textbf{0.213} & \textbf{0.826} & 82.0 & 0.697 & 0.071 & 0.714 & 51.0 \\
1620 slots, chunk-wise           & \textbf{22.63} & 0.854 & \textbf{0.213} & 0.820 & 80.7 & 0.705 & 0.096 & 0.795 & 58.0 \\
798 slots, chunk-wise            & -- & -- & -- & -- & -- & 0.682 & 0.061 & 0.678 & 30.0 \\
3192 slots, chunk-wise           & -- & -- & -- & -- & -- & \textbf{0.743} & \textbf{0.112} & \textbf{0.818} & \textbf{76.0} \\
1620 slots, w/o pos.             & 22.50 & 0.853 & 0.226 & 0.766 & 65.7 & -- & -- & -- & -- \\
1620 slots, w/o control          & 22.61 & \textbf{0.855} & 0.214 & 0.818 & \textbf{83.7} & -- & -- & -- & -- \\
1620 slots, w/o shared $A$, by $A$ & -- & -- & -- & -- & -- & 0.696 & 0.080 & 0.760 & 47.0 \\
1620 slots, w/o shared $A$, by $S$ & -- & -- & -- & -- & -- & 0.701 & 0.080 & 0.762 & 47.0 \\
5000 slots, learned tokens$^\dagger$ & 22.13 & 0.839 & 0.228 & 0.721 & 39.7 & -- & -- & -- & -- \\
\bottomrule
\end{tabular}
\end{table*}

\paragraph{Influence of control conditions.}
Training the encoder for 500 steps without the reconstruction control inputs leaves PSNR, SSIM, and LPIPS nearly unchanged, and target-region DINO changes only slightly. (0.818 against 0.826, with a VLM score of 83.7 against 82.0 (\cref{app:tab_abl}), suggesting that reconstruction training without control conditions suffices to learn informative memory selection.)

\paragraph{Variation of context encoder.}
\emph{Without source positions.} Feeding the collage directly to the generator without scattering discards source positions, producing nearly content-independent selection layouts and degrading all metrics at the same 1{,}620-slot budget. Its spatial selection profile is almost identical from clip to clip (mean pairwise correlation 0.997 against 0.19 for ReCollage; temporal profile 0.94 against 0.58; \cref{tab:layout}) and uncorrelated with motion ($r=-0.04$ against $+0.19$; \cref{app:exp_analysis}). It is worse on LPIPS and target-region DINO (0.766 against 0.826) and loses 16.3 VLM points. 

\emph{Learned tokens.} The encoder compresses the input video into 5{,}000 new learned embeddings instead of VAE tokens. They are accessed by the decoder VDM through a dedicated context branch. This setting further degrades performance (DINO 0.721, VLM 39.7; \cref{app:tab_abl}), although it uses even more memory slots.

\paragraph{Number of memory slots.}
Increasing chunk-wise memory slots from 798 to 1{,}620 to 3{,}192 raises the VLM consistency score from 30.0 to 58.0 to 76.0 and target similarity (DINO) from 0.682 to 0.705 to 0.743 (\cref{app:tab_abl}), suggesting finer appearance retention.

\begin{table*}[t]
\centering
\footnotesize
\setlength{\tabcolsep}{3pt}
\caption{\textbf{Slot sharpening across encoder variants.} VDM: the reconstruction model $D_\theta$, whose latents are also the values; Input: the VAE used to compress the video input; Width: hidden size of the encoder blocks. Sharp from: first training step after which the mean largest assignment weight stays above 0.25 (median of five consecutive probes). Share@120: effective source tokens per slot, $1/\sum_j A_{ij}^2$, as a percentage of the history tokens, at step 120. Largest weight and tokens/slot: medians over the last 50 training steps. Loss: mean reconstruction loss over the first and the last 50 steps, comparable only within one VDM. $^\ast$Stopped at step 131.}
\label{tab:sharpen}
\begin{tabular}{@{}l l l c c c c c c c c c@{}}
\toprule
Data & VDM & Input & Width & Slots & Steps & s/step & Sharp from & Share@120 (\%) & Largest weight & Tokens/slot & Loss \\
\midrule
Text   & Wan2.1-1.3B & Wan2.1 & 1{,}536 & 9{,}360 & 404 & 344 & -- & 4.98 & 0.010 & 853 & 0.294 / 0.027 \\
Text   & Wan2.2-5B   & Wan2.1 & 1{,}536 & 2{,}430 & 131$^\ast$ & 114 & --$^\ast$ & 6.40 & 0.003 & 1{,}997 & 0.451 / 0.256 \\
Text   & Wan2.2-5B   & Wan2.1 & 3{,}072 & 2{,}430 & 634 & 121 & 210 & 2.07 & 0.544 & 2.9 & 0.443 / 0.126 \\
Text   & Wan2.2-5B   & Wan2.2 & 3{,}072 & 2{,}430 & 500 & $\approx$100 & 150 & 0.43 & 0.547 & 2.9 & -- \\
Text   & Wan2.1-1.3B & Wan2.1 & 3{,}072 & 2{,}430 & 500 & 292 & 170 & 0.73 & 0.490 & 3.5 & 0.284 / 0.031 \\
\midrule
Hand   & Wan2.2-5B-Control        & Wan2.2 & 3{,}072 & 1{,}620 & 560 & -- & 130 & 1.91 & 0.686 & 1.9 & -- \\
Camera & Wan2.2-5B-Control-Camera & Wan2.2 & 3{,}072 & 2{,}430 & 610 & -- & 190 & 1.16 & 0.518 & 3.2 & -- \\
\bottomrule
\end{tabular}
\end{table*}

\paragraph{Slot sharpening across encoder variants.}
\Cref{tab:sharpen} compares encoder variants that differ in the reconstruction model (VDM), in the latent space of the input video (the VAE used to compress the input video), and in the width of the encoder blocks; the variants share the training data (text-conditioned training datasets), slot grid, and optimization of \cref{app:imp_details}, and the jointly hand-and camera-controlled encoders are added for reference. Three observations demonstrate what sharpening requires.
First, every encoder with 3{,}072-channel transformer blocks sharpens, within 130--210 steps, to a plateau with a largest weight of 0.49--0.69 and 1.9--3.5 effective source tokens per slot, whatever its data, control, value latents, or VDM.
Second, the Wan2.2-5B VDM is not necessary: given the input compressed by the Wan2.1 VAE, shifting the Wan2.1-1.3B VDM to Wan2.2-5B, with the same width, delays the sharp step from step 170 to step 210, but reaches a similar plateau.
Third, neither 1{,}536-wide encoder sharpens within its budget. With the same VDM, input value domain, slots, and data, the narrow encoder concentrates more slowly than the wide one at every probed step (6.4\% against 2.1\% of the history tokens per slot at step 120), and its loss decreases more slowly (0.253 against 0.242 over steps 101--150); it was stopped at step 131, so this pair indicates rather than proves that encoder capacity is required. 
We conclude that sufficient encoder capacity strongly affects sharpening within the tested training budgets, whereas the latent space of the input video and the VDM only change its speed.

\begin{table*}[t]
\centering
\footnotesize
\setlength{\tabcolsep}{3.5pt}
\caption{\textbf{Training dynamics with a shared or a separate scatter.} Probes of \cref{app:exp_analysis}, every 10 steps on the current training clip; within a setting, both runs use the same data order and seed and thus see the same clip at every step (the text-conditioned runs up to step 250). Sharp from: as in \cref{tab:sharpen}, for the largest weight of $A$ or of $S$. Tokens/slot: median over the probes of the step window of the effective source tokens per slot, $1/\sum_j P_{ij}^2$ with $P=A$ or $S$. Agree: fraction of slots whose argmax is the same in $S$ and in $A$ of the same run. Loss: mean reconstruction loss over the step window, comparable only within one setting. $>$250: not reached by step 250; --: beyond the compared steps.}
\label{tab:scatter_dynamics}
\begin{tabular}{@{}l l c c ccc ccc ccc@{}}
\toprule
& & & & \multicolumn{3}{c}{Tokens/slot} & \multicolumn{3}{c}{Agree with $A$} & \multicolumn{3}{c}{Loss} \\
\cmidrule(lr){5-7}\cmidrule(lr){8-10}\cmidrule(lr){11-13}
Setting & Scatter & Matrix & Sharp from & 100--190 & 200--250 & 400--500 & 100--190 & 200--250 & 400--500 & 151--200 & 201--250 & 451--500 \\
\midrule
Text, 2{,}430 slots & Shared   & $A$ & 150    & 24.1 & 3.9  & -- &       &       &       & 0.2172 & 0.2031 & -- \\
                    & Separate & $A$ & $>$250 & 39.1 & 14.8 & -- &       &       &       & 0.2361 & 0.2236 & -- \\
                    &          & $S$ & $>$250 & 865  & 361  & -- & 0.121 & 0.222 & --    &        &        &    \\
\midrule
Hand, 1{,}620 slots & Shared   & $A$ & 130    & 21.2 & 3.0  & 2.2 &       &       &       & 0.1603 & 0.1470 & 0.1372 \\
                    & Separate & $A$ & 160    & 42.9 & 6.4  & 2.3 &       &       &       & 0.1709 & 0.1584 & 0.1383 \\
                    &          & $S$ & 220    & 592  & 21.0 & 2.5 & 0.235 & 0.590 & 0.928 &        &        &        \\
\bottomrule
\end{tabular}
\end{table*}

\begin{table}[t]
\centering
\footnotesize
\setlength{\tabcolsep}{3.5pt}
\caption{\textbf{Soft versus hard selection with a shared or a separate scatter} in reconstruction, on the 100 81-frame EgoDex clips of \cref{tab:softhard} (1{,}620 slots, step 500). Shared: ReCollage, $\widetilde V=A^\top AV$; separate: $\widetilde V=S^\top AV$, whose hard selection takes the argmax of $S$ while the collage $AV$ remains soft.}
\label{tab:scatter_softhard}
\begin{tabular}{@{}l l cccc@{}}
\toprule
Scatter & Soft/hard & PSNR$\uparrow$ & SSIM$\uparrow$ & LPIPS$\downarrow$ & DINO$\uparrow$ \\
\midrule
Shared   & Soft ($A^\top AV$)   & \textbf{25.94} & \textbf{0.945} & 0.136 & 0.946 \\
         & Hard (argmax)        & 25.74 & 0.944 & \textbf{0.127} & \textbf{0.951} \\
\midrule
Separate & Soft ($S^\top AV$)   & 25.78 & 0.943 & 0.136 & 0.945 \\
         & Hard (argmax of $S$) & 25.53 & 0.938 & 0.140 & 0.942 \\
\bottomrule
\end{tabular}
\end{table}

\begin{figure}[t]
\centering
\includegraphics[width=0.5\linewidth]{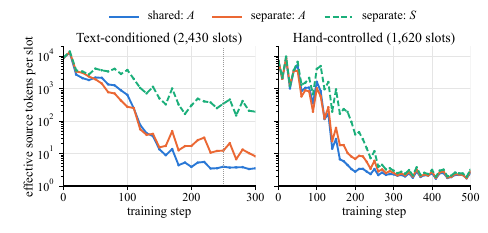}
\caption{\textbf{Effective source tokens per slot during training} (log scale) with the shared scatter of ReCollage ($A^\top AV$) and with a separate scatter ($S^\top AV$), for both $A$ and $S$ of the latter; probes as in \cref{tab:scatter_dynamics}. }
\label{fig:scatter_curves}
\end{figure}

\paragraph{Reusing the assignments for scattering.}
ReCollage scatters the collage back with the transpose of the matrix that gathered it, $\widetilde V=A^\top AV$ (\cref{eq:recollage_scatter}). To isolate the role of this reuse, we give the selection head a second pair of query and key projections on the same encoder features, which yields a separate assignment matrix $S$ of the same form as $A$, and scatter with it instead: $\widetilde V=S^\top AV$. The collage $AV$, the data order, the seed, and the schedule are unchanged; we train this variant in the text-conditioned (2{,}430 slots) and hand-controlled (1{,}620 slots) settings of \cref{app:imp_details}, for 300 and 500 steps.

\emph{Faster convergence.} Without reuse, both matrices sharpen later (\cref{fig:scatter_curves}, \cref{tab:scatter_dynamics}). In the hand-controlled setting, $A$ sharpens from step 160 instead of 130, and $S$ only from step 220; over steps 200--250, a slot still mixes 6.4 ($A$) and 21.0 ($S$) source tokens, against 3.0 with reuse. $S$ then converges onto $A$: over steps 400--500, 93\% of the slots pick the same token in both matrices, and all three matrices settle at 2.2--2.5 tokens per slot, i.e.\ the separate head eventually recovers the tied solution, about 100 steps later. In the text-conditioned setting, neither matrix reaches the sharpening criterion by step 250 (14.8 and 361 tokens per slot over steps 200--250, against 3.9 with reuse), and only 22\% of the slots agree. After step 80, the reconstruction loss without reuse is higher at every training step in both settings, by up to 10.1\% (text, steps 201--250) and 7.7\% (hand, steps 201--250); in the hand-controlled setting, the gap narrows to 0.8\% over steps 451--500 but never changes sign.

\emph{Better results.} At the end of training, reuse also gives the better encoder. In reconstruction (\cref{tab:scatter_softhard}), the soft paths are close (PSNR 25.94 against 25.78\,dB), but reuse achieves better results: the argmax of $A$ places native tokens at their source positions and improves LPIPS from 0.136 to 0.127 on all 100 clips, whereas the argmax of a separate $S$ only decides where the still-soft collage is placed, and all four metrics degrade (LPIPS 0.140, worse than the shared hard selection on all 100 clips). As a memory policy for person recall (\cref{app:tab_abl}), the separate versions reach a lower target similarity (0.696 and 0.701 against 0.705), margin (0.080 against 0.096), and correct rate (0.760 and 0.762 against 0.795), and a VLM score of 47.0 with either matrix against 51.0 for ReCollage in the same judging session. Picking the memory by $A$ or by $S$ makes no difference. At step 300 of the text-conditioned runs, the separate variant also selects less adaptively: on clips whose second half repeats a frozen frame, its $A$ spends 43\% of its coverage on the repeated half, against 21\% with reuse (49\% for a uniform layout), and its temporal coverage profile is more alike across clips (0.63 against 0.38 on 81-frame clips, measured as in \cref{tab:layout}).
Reusing $A$ thus improves both what a slot reads and where its content is placed, which we believe is why the shared encoder sharpens earlier and reaches a lower loss.

\section{Limitations}
\label{app:limitation}

ReCollage has three main limitations. First, the slot count is fixed during training and cannot automatically expand or shrink with historical content. Second, reconstruction learns to preserve informative history without knowing which evidence generation will require; query-dependent recall may therefore benefit from combining ReCollage with retrieval. Third, training-free integration with existing autoregressive models remains limited by their ability to exploit sparse history, which they have not been explicitly trained to consume. For example, we observe that LingBot-World v2 can fail to faithfully recover an early view during a later revisit, even when the whole history is in its KV cache (\cref{app:exp_camera}, \cref{fig:lingbot_limit}). A promising direction is to fine-tune a bidirectional teacher with ReCollage memory, then adapt and distill it into a memory-conditioned autoregressive generator using approaches such as Self Forcing~\cite{huang2025selfforcing} or Causal Forcing~\cite{zhu2026causalforcing}. We leave adaptive slot budgets, retrieval integration, and memory-conditioned training and distillation to future work.

\end{document}